\pdfoutput=1
\PassOptionsToPackage{numbers,sort&compress}{natbib}
\PassOptionsToPackage{reqno}{amsmath}
\documentclass[aos,preprint]{imsart}
\setpkgattr{abstract}{width}{30pc} 

\usepackage[T1]{fontenc}
\usepackage[lining,ScaleRM=1.02]{libertinus-type1}
\usepackage{microtype}

\usepackage[numbers,sort&compress]{natbib}
\usepackage[dvipsnames]{xcolor}
\usepackage[shortlabels,inline]{enumitem}
\usepackage{amsmath,amssymb,booktabs,bm}
\usepackage{amsthm}
\newtheorem{theorem}{Theorem}
\newtheorem{proposition}{Proposition}

\theoremstyle{definition}%
\newtheorem{remark}{Remark}
\usepackage{colortbl}
\usepackage{multirow}
\newcommand{\oursrow}{\rowcolor{gray!15}}
\usepackage{subcaption}
\usepackage{graphicx}
\usepackage{float}
\usepackage{wrapfig}
\usepackage{pgfplots}
\usetikzlibrary{calc}
\pgfplotsset{compat=1.18}
\usepackage[hidelinks,pagebackref,breaklinks]{hyperref}
\usepackage[capitalize,noabbrev]{cleveref}
\AtBeginDocument{%
  \crefname{section}{Section}{Sections}\Crefname{section}{Section}{Sections}%
  \crefname{table}{Table}{Tables}\Crefname{table}{Table}{Tables}%
  \crefname{figure}{Figure}{Figures}\Crefname{figure}{Figure}{Figures}%
  \crefname{equation}{Equation}{Equations}\Crefname{equation}{Equation}{Equations}%
  \crefname{algorithm}{Algorithm}{Algorithms}\Crefname{algorithm}{Algorithm}{Algorithms}%
  \crefname{appendix}{Appendix}{Appendices}\Crefname{appendix}{Appendix}{Appendices}%
  \crefname{subappendix}{Appendix}{Appendices}\Crefname{subappendix}{Appendix}{Appendices}%
  \crefname{subsubappendix}{Appendix}{Appendices}\Crefname{subsubappendix}{Appendix}{Appendices}%
}
\usepackage{algorithm}
\usepackage{algpseudocode}
\IfFileExists{kotex.sty}{\usepackage{kotex}}{}

\definecolor{GoogleRed}{RGB}{234, 67, 53}
\definecolor{GoogleBlue}{RGB}{66, 133, 244}
\definecolor{GoogleGreen}{RGB}{52, 168, 83}
\definecolor{ourlightblue}{RGB}{232, 240, 254}
\definecolor{KWRed}{RGB}{134, 67, 53}
\definecolor{KWBlue}{RGB}{0, 133, 200}
\definecolor{KWGreen}{RGB}{110, 170, 120}
\definecolor{KWlightblue}{RGB}{232, 240, 254}

\hypersetup{
colorlinks = true,
urlcolor = KWRed,
linkcolor = KWGreen,
citecolor = KWBlue,
}

\makeatletter
\providecommand{\@LN}[2]{}
\providecommand{\@LN@col}[1]{}
\makeatother

\makeatletter
\renewcommand\section{\@startsection{section}{1}{\z@}{-\bigskipamount}{4pt}%
  {\normalsize\upshape\bfseries\mathversion{bold}\raggedright}}
\renewcommand\subsection{\@startsection{subsection}{2}{\z@}{-\bigskipamount}{3pt}%
  {\normalsize\upshape\bfseries\mathversion{bold}\raggedright}}
\def\cask@capsf{\count@=`\A \loop \sfcode\count@=1000 \ifnum\count@<`\Z \advance\count@\@ne \repeat}
\patchcmd{\paragraph}{\normalsize\itshape}{\normalsize\bfseries\cask@capsf}{}{\PackageError{preamble}{paragraph title patch failed}{}}
\makeatother
\usepackage{needspace}
\makeatletter
\newcommand{\headneedspace}[1]{\if@nobreak\else\needspace{#1}\fi}
\makeatother
\pretocmd{\section}{\headneedspace{5\baselineskip}}{}{}
\pretocmd{\subsection}{\headneedspace{5\baselineskip}}{}{}
\pretocmd{\paragraph}{\headneedspace{3\baselineskip}}{}{}
\setpkgattr{title}{size}{\large\mdseries\upshape}
\setpkgattr{author}{size}{\normalsize\upshape}
\setpkgattr{author}{prefix}{}
\setpkgattr{address}{size}{\footnotesize\itshape}
\makeatletter
\def\setaftersec@dot#1{%
  \if@autosecdot
    \setbox0=\hbox{#1}%
    \ifdim\wd0>0\p@ \def\aftersec@dot{\@addpunct{.}}\else \def\aftersec@dot{}\fi
  \fi}
\makeatother
\DeclareCaptionLabelFormat{aosfig}{Figure~#2}
\DeclareCaptionLabelFormat{aostab}{Table~#2}
\makeatletter
\AtBeginDocument{\let\cask@makecaption\@makecaption}
\def\starttable@hook{\let\@makecaption\cask@makecaption}
\makeatother
\makeatletter
\let\specialsection\section
\def\@appsectionnostar#1{\def\section@numbersep{.}\specialsection{#1}}
\AddToHook{env/appendix/begin}{\crefalias{section}{appendix}\crefalias{subsection}{subappendix}}
\newtheoremstyle{plain}{\medskipamount}{\medskipamount}{\itshape}{}{\bfseries}{.}{.5em}{}
\newtheoremstyle{definition}{\medskipamount}{\medskipamount}{\normalfont}{}{\bfseries}{.}{.5em}{}
\renewenvironment{proof}[1][\proofname]{\par\pushQED{\qed}\normalfont\topsep6\p@\@plus6\p@\relax
  \trivlist\item[\hskip\labelsep\itshape#1\@addpunct{.}]\ignorespaces}{\popQED\endtrivlist\@endpefalse}
\renewcommand{\proofname}{Proof}
\def\journal@name{}
\makeatother
\setpkgattr{title}{case}{}
\setpkgattr{title}{size}{\Large\bfseries\mathversion{bold}}
\setpkgattr{author}{size}{\normalsize\bfseries\upshape}
\setpkgattr{address}{size}{\small\upshape\mdseries}

\makeatletter
\setpkgattr{title}{size}{\LARGE\bfseries\mathversion{bold}}
\setpkgattr{authors}{skip}{26\p@}
\makeatother

\makeatletter
\def\do@not@check@textbox@alter{}%
\renewcommand\@ptsize{0}
\input{size10.clo}
\makeatother
\usepackage[a4paper,left=2.5cm,right=2.5cm,top=3cm,bottom=3cm,footskip=30pt]{geometry}
\normalsize
\usepackage{fancyhdr}
\makeatletter
\fancypagestyle{camfirst}{\fancyhf{}\renewcommand{\headrulewidth}{1pt}%
  \renewcommand{\headrule}{{\color{gray}\hrule\@height\headrulewidth\@width\headwidth}}}
\renewcommand\section{\@startsection{section}{1}{\z@}{-3ex \@plus -4pt \@minus -3pt}{5pt}%
  {\fontsize{13}{15}\selectfont\upshape\bfseries\mathversion{bold}\raggedright}}
\renewcommand\subsection{\@startsection{subsection}{2}{\z@}{-2.5ex \@plus -3pt \@minus -2pt}{2pt}%
  {\normalsize\upshape\bfseries\mathversion{bold}\raggedright}}
\pretocmd{\section}{\headneedspace{5\baselineskip}}{}{}
\pretocmd{\subsection}{\headneedspace{5\baselineskip}}{}{}
\let\specialsection\section
\makeatother
\DeclareCaptionLabelSeparator{pipe}{ $\vert$ }
\makeatletter
\AtBeginDocument{\def\author@sep@by@number#1{\ifnum#1=\author@num\else\unskip\unkern\hskip1em\relax\fi\ignorespaces}}
\makeatother
\AtBeginEnvironment{tabular}{\ifdefined\figureversion\figureversion{tabular}\fi}
\newcommand{\globeicon}{\raisebox{-0.18em}{\begin{tikzpicture}[x=1em,y=1em,line width=0.065em,draw=KWBlue]\draw (0,0) circle (0.45);\draw (0,0) ellipse (0.19 and 0.45);\draw (-0.45,0) -- (0.45,0);\draw (-0.40,0.21) -- (0.40,0.21);\draw (-0.40,-0.21) -- (0.40,-0.21);\end{tikzpicture}}}
\newcommand{\codeicon}{\raisebox{-0.18em}{\begin{tikzpicture}[x=1em,y=1em,line width=0.065em,draw=KWBlue,line cap=round,line join=round]\draw (-0.22,0.28) -- (-0.5,0) -- (-0.22,-0.28);\draw (0.22,0.28) -- (0.5,0) -- (0.22,-0.28);\draw (0.09,0.4) -- (-0.09,-0.4);\end{tikzpicture}}}
\makeatletter
\setpkgattr{title}{size}{\LARGE\bfseries\mathversion{bold}}
\setpkgattr{author}{size}{\fontsize{11}{15}\selectfont\upshape\mdseries}
\setpkgattr{address}{size}{\small\upshape\mdseries}
\setpkgattr{abstract}{width}{\textwidth}
\setpkgattr{abstract}{size}{\normalsize\upshape\mdseries}%
\setpkgattr{abstract}{indent}{\z@\@gobble}%
\setpkgattr{thebibliography}{size}{\small}%
\makeatother

\hypersetup{
  pdftitle={Video KV Cache Compression via Coverage-Aware Selection},
  pdfauthor={Kunwoong Kim, JB Kim, Suhyeok Jang, Woomin Song, Sihyun Yu, Daewon Choi, Jinwoo Shin}
}

\makeatletter
\gdef\user@hy@title{Video KV Cache Compression via Coverage-Aware Selection}
\gdef\user@hy@author{Kunwoong Kim, JB Kim, Suhyeok Jang, Woomin Song, Sihyun Yu, Daewon Choi, Jinwoo Shin}
\makeatother

\begin{document}
\begin{frontmatter}
\title{Video KV Cache Compression\protect\\ via Coverage-Aware Selection}
\runtitle{}

\begin{aug}
\author{\fnms{Kunwoong}~\snm{Kim}}
\author{\fnms{JB}~\snm{Kim}}
\author{\fnms{Suhyeok}~\snm{Jang}}
\author{\fnms{Woomin}~\snm{Song}}
\author{\unskip\protect\\ \fnms{Sihyun}~\snm{Yu}}
\author{\fnms{Daewon}~\snm{Choi}}
\author{\fnms{Jinwoo}~\snm{Shin}}
\address{KAIST AI}
\address{{\upshape\texttt{\{kunwoong.kim, jb.kim, jasuhe900, woomin.song,}\\ \texttt{sihyun.yu, daeone0920, jinwoos\}@kaist.ac.kr}}}
\runauthor{}
\end{aug}

\vspace{0.4in}
{\centering\large\bfseries Abstract\par}\vspace{1.6ex}
\begin{abstract}
    Video transformers store the key-value (KV) vectors of past tokens in a cache to accelerate inference, but for growing inputs such as streaming video, this cache requires substantial memory and computation.
    Nearby video frames often show repeated content, producing similar KVs whose redundancy should be judged by their effect on the attention output.
    Existing methods typically rely on individual KV scores or feature similarity, which do not quantify this visual redundancy in terms of the attention output.
    We therefore evaluate this redundancy through substitution, deriving a pairwise substitution cost from an upper bound on the first-order attention output change when one KV replaces another.
    Treating this cost as a dissimilarity between KVs, we propose \textbf{CASK (Coverage-Aware Selection of KVs)}, a new video KV cache compression method that maximizes coverage, i.e., how well the selected KVs can substitute for the evicted ones.
    As exactly maximizing coverage is NP-hard, CASK combines a factorized cost with an efficient greedy algorithm based on the monotone and submodular structure of the coverage.
    Experiments show that, compared to baselines under the same KV cache budget, CASK improves the accuracy of the strongest baseline by up to 10.8\% on video understanding benchmarks, and it also improves video generation quality.
\end{abstract}

\end{frontmatter}
\thispagestyle{camfirst}
\begin{center}
\globeicon\ \textbf{Project page:} \href{https://kwkimonline.github.io/cask}{\nolinkurl{kwkimonline.github.io/cask}}
\qquad
\codeicon\ \textbf{Code:} \href{https://github.com/kwkimonline/cask}{\nolinkurl{github.com/kwkimonline/cask}}
\end{center}
\bigskip

\begin{figure}[H]
\centering
\includegraphics[width=0.96\textwidth]{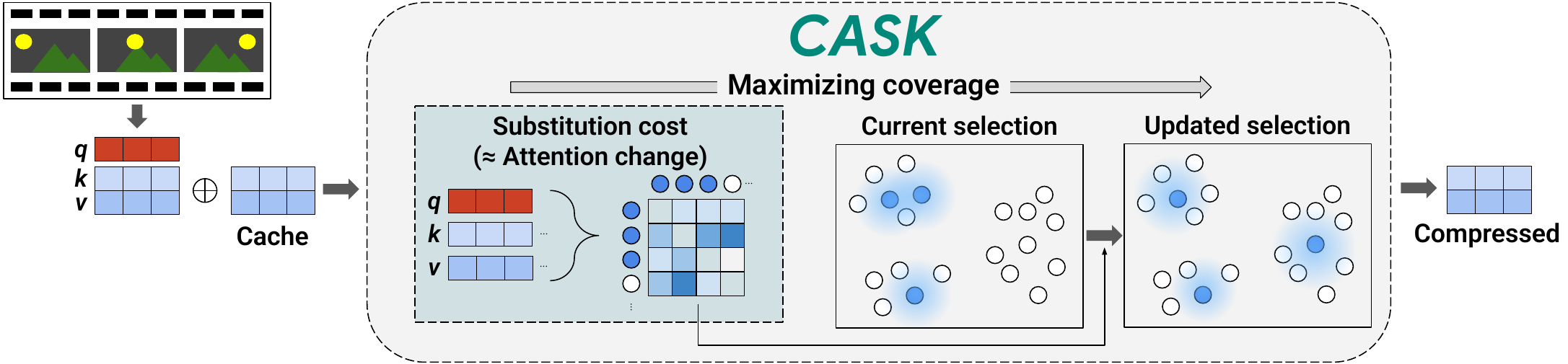}
\caption{
\textbf{Video KV cache compression using CASK.}
The KVs ($\mathbf k,\mathbf v$) of the new frames are combined with the cache to form the candidate KVs.
Using the substitution cost derived from a bound on the first-order attention output change under visual queries ($\mathbf q$) from the observed visual context, CASK selects KVs (blue) from past and new frames to maximize coverage (shaded region).
}
\label{fig:cask_overview}
\end{figure}

\clearpage

\section{Introduction}\label{sec:intro}

Transformer-based models for video processing show strong performance across diverse applications, e.g., video understanding with vision-language models and autoregressive video generation \cite{bai2025qwen25vl,li2024llavaonevision,bai2025qwen3vl,chen2024internvl25,huang2025selfforcing,zhu2026causalforcing,yin2025causvid}.
These models increasingly process long and continuously growing videos, where information from earlier frames should remain accessible for subsequent understanding or generation \cite{bai2025qwen3vl,li2024llavaonevision, chen2024videollmonline,zhang2024flashvstream,xu2026streamingvlm}.
To avoid redundant computation during autoregressive inference, transformers store the key-value (KV) vectors of previously processed tokens \cite{xiao2023streamingllm}.
However, retaining KVs from an increasing number of video frames introduces substantial memory usage and attention cost, particularly for long or streaming videos.
This highlights the need for reducing the memory and computation overhead in KV cache compression, while retaining information needed later \cite{yang2025streammem,kim2025infinipotv,zhang2026hermes,ning2026livevlm,mahdizadeh2026cords}.

Existing KV compression methods typically select KVs based on individual scores, such as attention scores \cite{zhang2023h2o,liu2023scissorhands,li2024snapkv,cai2024pyramidkv,zhang2026hermes,yang2025streammem}, recency \cite{xiao2023streamingllm,kim2025infinipotv,yang2025streammem}, or the attention output error of evicting each KV independently \cite{goel2025caote,feng2025criticalkv}. Other methods consider redundancy among KVs using key or feature similarity \cite{li2025graphkv,mahdizadeh2026cords,kumari2024bumblebee,sun2026minimalretention}.
However, neither approach directly captures how well the retained KVs can substitute for the evicted ones in the attention output.
Individual scores can overlook visual redundancy,
while similarity-based methods measure redundancy without the queries and the attention output.
This suggests that KV selection should consider both the relationships among KVs and their effects on the attention output.

This is especially important for videos.
For example, when a camera slowly pans across a room, nearby frames show the same walls and furniture and thus produce many similar KVs \cite{huang2024prunevid,yang2024visionzip,kim2025infinipotv}.
Retaining all of them wastes the cache on visual redundancy, whereas retaining only one of them may be enough, so KVs should be selected together rather than one by one.
New objects and views also enter as the camera moves, so retaining redundant KVs can leave less room for new content.
Therefore, we ask the following question:
\textit{
How can we efficiently select KVs that best substitute for the evicted ones?
}

\paragraph{Our proposed approach.}

Motivated by this question, we propose \textit{CASK (Coverage-Aware Selection of KVs)}, a new KV cache compression method for video transformers that selects the set of KVs that maximizes \textit{coverage}, which is defined by how well the selected KVs can substitute for the evicted ones.
As the attention output depends on the queries, we use the visual queries (the query vectors of the observed video frames).
These queries let us compare cached KVs by how the observed frames attend to them.
To rigorously measure how well one KV substitutes for another, we define a \textit{substitution cost} derived from an upper bound on the first-order attention output change when one KV is replaced.
Technically, the upper bound consists of the difference between the values and the attention difference between the keys under the observed visual queries.
The substitution cost thus measures visual redundancy through evaluating the attention output.
It also serves as a dissimilarity between KVs for the coverage-aware selection, whereas existing facility-location based methods rely on feature similarity, which does not consider the attention output \cite{mahdizadeh2026cords,cho2026floc}.

However, each video frame contributes many visual tokens, making pairwise cost computation expensive as frames accumulate, and exactly maximizing coverage is NP-hard.
To resolve this issue, we use three strategies.
(i) We factorize the attention difference with a statistic of the visual queries, so that computing all pairwise costs no longer grows with the number of visual queries.
(ii) Coverage has a monotone and submodular structure, for which standard sequential greedy admits a theoretical approximation guarantee \cite{nemhauser1978analysis}.
Following this, we apply an efficient approximate greedy algorithm that adds several KVs per round and then refines the selected KVs only when the coverage increases.
(iii) We share the selected KV positions within groups of layers having similar attention, reducing the number of selections.

We evaluate CASK on two tasks: video understanding and video generation.
On five streaming and offline video understanding benchmarks, CASK outperforms the baselines under the same KV cache budget, improving accuracy of the strongest baseline by up to 10.8\% on Video-MME and 9.9\% on LVBench.
For video generation, we consider forcing-based causal video continuation and action-conditioned generation, where CASK also mostly outperforms the baselines.
For example, in causal video continuation, CASK achieves higher PSNR and SSIM and lower LPIPS than all baselines, at 18K cache budget.

\vspace{0.06in}\noindent
Our contributions can be summarized as follows:
\begin{itemize}
    \item[$\diamond$] We formulate video KV cache compression as selecting a set of KVs that maximizes coverage, i.e., how well the selected KVs substitute for the evicted ones.
    \item[$\diamond$] We derive the substitution cost from an upper bound on the first-order attention output change of replacing one KV with another KV, under visual queries from the observed visual context.
    \item[$\diamond$] We propose CASK, a new video KV cache compression method that selects the KVs by maximizing the coverage with efficient procedure.
    We evaluate CASK on video understanding and autoregressive video generation, and show that CASK outperforms existing baseline methods.
\end{itemize}

\section{Related Work}\label{sec:related}

\paragraph{KV cache compression.}

KV cache compression has been widely studied for efficient transformer-based long-context inference.
Many methods use attention scores \cite{zhang2023h2o,liu2023scissorhands,li2024snapkv,cai2024pyramidkv}, while recency-based methods select KVs at initial and recent positions \cite{xiao2023streamingllm}.
Several works consider similarity and diversity among KVs \cite{kumari2024bumblebee,li2025graphkv,sun2026minimalretention,park2025keydiff}, and others reduce the cache by merging evicted KVs into the remaining ones \cite{zhang2024cam,tian2025keepkv,khalaf2026anchorkv}.
More closely related to our motivation, query vector information has been used to estimate KV importance or attention \cite{devoto2025expectedattention,zweiger2026attentionmatching}, while some others evaluate the output change induced by compression \cite{goel2025caote,feng2025criticalkv}.
These methods typically score individual KVs by their estimated effect on the attention output, whereas CASK compares two KVs by how well one can replace the other.
Also, question-agnostic compression builds a reusable cache before future questions arrive \cite{kim2025kvzip,kim2026fastkvzip,lin2026echopress,wesch2026kvsquared}, and CASK shares this setting by using visual queries from the observed video.

\paragraph{Video understanding.}

KV cache compression for long video understanding requires preserving information from earlier frames as the video grows.
Existing methods exploit multimodal attention patterns, temporal redundancy, and cache statistics to reduce the accumulated visual tokens \cite{wan2024lookm,wan2025meda,kim2025infinipotv,yang2025streammem,zhang2026hermes,chen2024fastv,yang2024visionzip,huang2024prunevid}.
In streaming video, recent works also use incoming observations and relationships among cached KVs to update the cache \cite{ning2026livevlm,pang2026dscache}.
A closely related direction selects KVs by considering similarity in both key and value spaces \cite{mahdizadeh2026cords,cho2026floc}.
CASK also selects representative KVs, but it compares them by the substitution cost and selects the KVs that best `cover' all candidates.

\paragraph{Autoregressive video generation.}

In video generation tasks, forcing-based methods autoregressively generate videos with KV caching \cite{huang2025selfforcing,zhu2026causalforcing}.
As the generation proceeds, the growing visual history raises the problem of managing KV cache, specifically in long video generation \cite{ji2026forcingkv,cai2026focusedforcing,luo2026futureforcing}.
One direction is to fine-tune the model for long video generation \cite{yang2025longlive,liu2025rollingforcing}, while training-free methods manage the cache at inference time.
These methods preserve past information by selecting attention sinks and recent frames or by compressing past KVs into memory \cite{yesiltepe2025infinityrope,li2026rollingsink,kim2026memrope,yi2025deepforcing}.
CASK also considers the training-free setting, but selects KVs by the substitution cost under the visual queries from the newly generated block.
We compare CASK with training-free cache policies for causal video continuation \cite{yi2025deepforcing} and action-conditioned generation \cite{yang2026stableworld}.

\section{CASK (Coverage-Aware Selection of KV\texorpdfstring{\NoCaseChange{s}}{s})}\label{sec:method}

A key property of CASK is that we view video KV cache compression from the perspective of substitution.
At compression step, we re-consider past and incoming visual KVs together, using the observed frames to evaluate which visual content is already represented in the cache.
In \cref{sec:representative_selection}, we first formulate the selection as maximizing the coverage, in \cref{sec:substitution_cost}, we derive the substitution cost from an upper bound on the first-order attention output change, and in \cref{sec:efficient_selection}, we make the selection more efficient.

\subsection{Cache compression as coverage maximization}\label{sec:representative_selection}

Video transformers process visual tokens corresponding to spatial regions across frames, such as encoded image patches or latent video patches.
For a fixed attention layer and KV head, we denote the KV pair of visual token $i$ by $\mathbf x_i=(\mathbf k_i,\mathbf v_i)$.
We consider a candidate KV $\mathbf x_i$ and a possible substitute KV $\mathbf x_j$.
We compare KVs across spatial positions and frames, so repeated content need not stay at the same patch location.
To select KVs, we compare two KVs by a given \textit{dissimilarity} $c(\mathbf x_i,\mathbf x_j)\geq 0$, which should be small when $\mathbf x_j$ can substitute for $\mathbf x_i$ and is zero when $j=i$.

\paragraph{Problem formulation.}
CASK selects a set $\mathcal J$ of KVs that covers all candidates, where a candidate $\mathbf x_i$ is covered by its best (lowest-cost) substitute in $\mathcal J$ with cost $\min_{\mathbf x_j\in\mathcal J}c(\mathbf x_i,\mathbf x_j).$
Given a limited KV cache budget $n$, the compressed KV cache $\mathcal J$ is obtained by solving
\begin{equation}\label{eq:selection}
    \min_{|\mathcal J|=n}\sum_i\min_{\mathbf{x}_j \in \mathcal J} c(\mathbf x_i,\mathbf x_j).
\end{equation}
\cref{eq:selection} is equivalent to maximizing the \textit{coverage}:
\begin{equation}\label{eq:coverage}
    \mathrm{Cov}(\mathcal J) := \sum_i\Big( \bar c_i -\min_{\mathbf x_j\in\mathcal J}c(\mathbf x_i,\mathbf x_j)\Big),
\end{equation}
which measures how much the selected set reduces the sum of the lowest costs of all candidates relative to the reference cost $\bar c_i := \max_{j} c(\mathbf x_i,\mathbf x_j)$ over all candidates, with $\mathrm{Cov}(\varnothing)=0$.

In a video, the same object or background appears in many patches of nearby frames, and their KVs can often substitute for each other.
A selected KV that substitutes for repeated patches reduces their costs in \cref{eq:selection}.
A KV showing a different object or view can then be useful if it reduces the costs of patches that remain poorly covered.
Unlike prior uses of this facility-location objective with a geometric distance between vectors \cite{mahdizadeh2026cords,cho2026floc}, we define the dissimilarity as the \textit{substitution cost}, which we derive in \cref{sec:substitution_cost}, and which bounds the first-order attention output change when $\mathbf x_i$ is substituted by $\mathbf x_j$.
Since the attention output depends on the queries, this cost uses \textit{visual queries}, i.e., the query vectors of the visual tokens from the observed visual context (e.g., observed frames or newly generated blocks) rather than a text question, which we specify in \cref{sec:substitution_cost}.
However, exactly solving \cref{eq:selection} is NP-hard \cite{kariv1979pmedian}, and computing all pairwise costs is also expensive, which we address through an efficient approximation algorithm in \cref{sec:efficient_selection}.

\subsection{Dissimilarity between KVs: substitution cost}\label{sec:substitution_cost}

We consider the attention output change when $\mathbf x_i$ is replaced by $\mathbf x_j$, with all other KVs fixed.
To describe the effect of this substitution, we use a first-order approximation instead of exact calculation of the attention output change, since it requires softmax renormalization for every pair of KVs.
We measure this change with $m$ given visual queries $\{\mathbf q_{\ell}\}_{\ell=1}^{m}$.
We obtain these queries from incoming frames in streaming video understanding, sample them from all frames observed so far in offline video understanding, and use the newly generated block in video generation.
For each visual query $\mathbf q_{\ell}$, let $a_i(\mathbf q_{\ell})$ denote the attention weight assigned to $\mathbf{x}_{i}$ and $ w_i := \frac1m\sum_{\ell=1}^{m}a_i(\mathbf q_{\ell}) $ denote its average.
Formally, the \textit{substitution cost} of replacing $\mathbf{x}_{i}$ with $\mathbf{x}_{j}$ is defined as:
\begin{equation}\label{eq:substitution_cost}
    c(\mathbf x_i,\mathbf x_j) := w_i \Big( \underbrace{\|\mathbf v_i-\mathbf v_j\|_2^2}_{\text{value difference}}
    + 4M^2 \underbrace{\|\mathbf k_i-\mathbf k_j\|_{\mathbf S_i}^2}_{\text{attention difference}} \Big),
\end{equation}
where $\|\mathbf u\|_{\mathbf S_i}^2 = \mathbf u^\top\mathbf S_i\mathbf u$ with
$ \mathbf S_i := \frac{\sum_{\ell=1}^{m}a_i(\mathbf q_{\ell}) \mathbf q_{\ell}\mathbf q_{\ell}^\top}{d\sum_{\ell=1}^{m}a_i(\mathbf q_{\ell})}, $
$d$ is the dimension of the keys and queries, and $M := \max_{i}\|\mathbf v_i-\bar{\mathbf v}\|_2$ with $\bar{\mathbf{v}}$ being the mean of all $\mathbf{v}_{i}$.
The weight $w_i$ emphasizes candidates that receive more attention, and the cost $c(\mathbf x_i,\mathbf x_j)$ is small when $\mathbf x_j$ provides similar content and behaves similarly to $\mathbf{x}_{i}$ under the visual queries.
For patches showing the same object across frames, the cost considers both the content in their values and how the observed frames attend to their keys.
Note that by definition, $c(\mathbf x_i,\mathbf x_j) \neq c(\mathbf x_j,\mathbf x_i)$ in general, meaning that the substitution cost is directional.

Let $\dot{\mathbf y}_{i\rightarrow j}(\mathbf q_{\ell})$ denote the first-order change of the attention output for the visual query $\mathbf q_{\ell}$ when $\mathbf x_i$ is replaced by $\mathbf x_j$.
Then the substitution cost bounds this change:
\begin{equation}\label{eq:substitution_bound}
    \underbrace{
    \frac1m\sum_{\ell=1}^{m}\big\|\dot{\mathbf y}_{i\rightarrow j}(\mathbf q_{\ell})\big\|_2^2}_{\text{attention output change}}
    \leq 2c(\mathbf x_i,\mathbf x_j).
\end{equation}
Rigorous derivations and proofs are given in \cref{sec:app_method}.

\begin{remark}[Interpretation of the substitution cost]\label{rem:comparison}
    Every term in \cref{eq:substitution_cost} (including $w_i$, $4M^2$, and $\mathbf S_i$) directly follows from the upper bound on the first-order attention output change rather than from a heuristic design.
    Thus, unlike attention score-based ranking \cite{zhang2023h2o,zhang2026hermes,yang2025streammem}, CASK avoids retaining many similar KVs from nearby frames, and unlike key similarity-based approaches \cite{li2025graphkv,park2025keydiff}, it does not regard KVs with close keys but different values as redundant.
    Output-based methods \cite{goel2025caote,feng2025criticalkv} also look at the attention output, but they measure the effect of evicting individual KV.
    CASK instead asks whether the selected KVs can substitute for each evicted KV, in view of a set.
    Existing coverage-based methods \cite{mahdizadeh2026cords,cho2026floc} compare them by a geometric feature distance, which does not explicitly consider the queries or attention output.
    We compare CASK with the coverage-based method of \cite{mahdizadeh2026cords} in \cref{sec:app_experiments}, where we show that CASK is more accurate in video understanding.
\end{remark}

\subsection{Efficient KV selection algorithm}\label{sec:efficient_selection}

Solving \cref{eq:selection} requires the substitution costs of all pairs of candidate KVs and a search over all KVs, both of which are expensive for the thousands of KVs in every layer and KV head.
We address this issue with the following three techniques, which reduce the cost of computing the substitution cost, the KV selection, and the number of KV selections, respectively.

\paragraph{(i) Factorized cost.}

First, we reduce the computation required to calculate all pairwise costs.
Computing the attention weights takes $O(Nmd)$ operations for $N$ candidate KVs, while directly calculating $c$ for all pairs takes $O(N^2md)$.
Using the quadratic terms inside $c$, we approximate $\mathbf S_i$ by the shared second moment $\mathbf S := \frac{1}{md}\sum_{\ell=1}^{m}\mathbf q_{\ell}\mathbf q_{\ell}^\top.$
Precisely, we define
$ \widetilde c(\mathbf x_i,\mathbf x_j) := w_i \big(\|\mathbf v_i-\mathbf v_j\|_2^2+4M^2\|\mathbf k_i-\mathbf k_j\|_{\mathbf S}^2\big). $
This approximation separates the average attention weight from the attention difference, and the query statistic can be reused for all KVs.
It reduces the cost of computing all pairwise costs from $O(N^2md)$ to $O(N^2d+(N+m)d^2)$.
We prove that the total approximation error is bounded by a constant not depending on the number of candidates, as shown in \cref{sec:app_method}.
Further, \cref{sec:app_experiments} shows the factorized cost largely preserves the order of the exact cost (a median Spearman correlation of 0.91).

\paragraph{(ii) Greedy selection and refinement.}

As shown in \cref{sec:app_method}, the coverage in \cref{eq:coverage} is monotone and submodular, i.e., adding a KV never decreases it, and the gain from adding a KV is smaller when the selected set is larger.
Exactly maximizing it over a large candidate set is still expensive, but using a standard greedy algorithm (adding one KV at a time) achieves at least $1-1/e$ of the optimal coverage \cite{nemhauser1978analysis}.
In practice, we start from a weighted medoid and add several KVs per round for efficiency.
We then assign each candidate to its lowest-cost selected KV, and replace each selected KV with the candidate closest to the weighted average of the candidates assigned to it \cite{park2009simple}.
We accept a refinement only when it lowers the cost.
Thus, refinement never decreases the coverage, and \cref{sec:app_method} gives the details.

\paragraph{(iii) Layer grouping.}

To further reduce the computational cost across multiple transformer layers, we share the selected KV positions across layers with similar attention behavior.
Motivated by previous work that analyzed cross-layer similarities to share attention maps or KV states \cite{xiao2019sharing,liu2024minicache,brandon2024cla,wu2024lckv,cai2024pyramidkv}, CASK shares the selected positions across layers in a group, while each layer stores its own KV vectors.
At the first compression step, we group layers with similar attention distributions, and select one set of positions per group by the sum of the substitution costs over its layers.
This reduces the number of selection problems, while every layer still contributes to the selection through its own substitution cost in the sum, and the coverage under the summed cost is still monotone and submodular.

\begin{figure*}[t]
\centering
\includegraphics[width=0.95\linewidth]{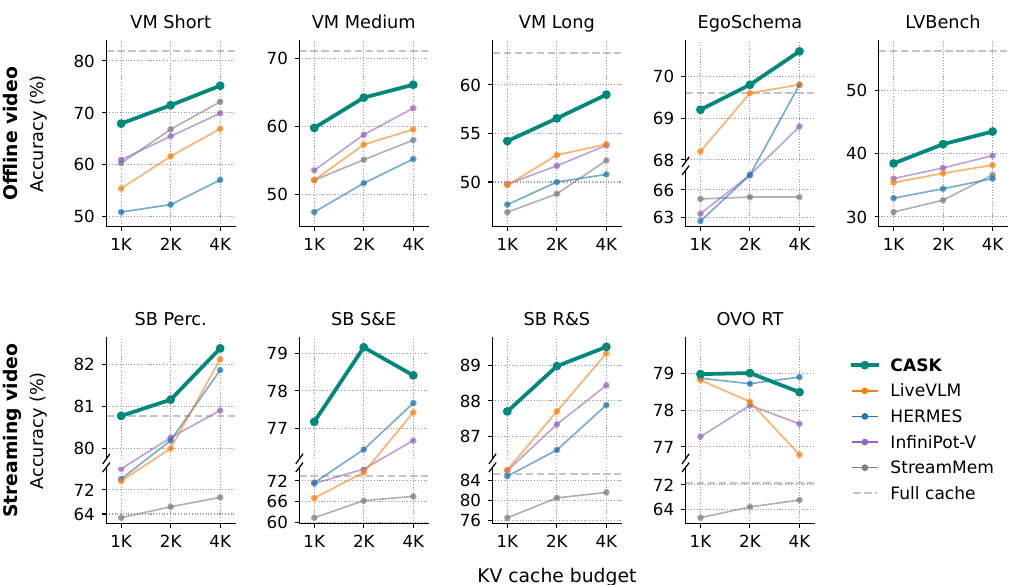}
\caption{
\textbf{Video understanding performance}: KV cache budget vs. accuracy (\%) on the video understanding benchmarks.
(Top) offline video benchmarks: Video-MME (VM), EgoSchema, and LVBench.
(Bottom) streaming video benchmarks: StreamingBench (SB) and OVO-Bench real-time visual perception (OVO RT).
The dashed gray line is the result when using the full cache.
}
\label{fig:pareto}
\end{figure*}

\section{Experiments}\label{sec:experiments}

In this section, we experimentally compare CASK with existing baselines on video understanding and video generation.
Video understanding is to assess whether the selected cache remains useful for later questions, while video generation is for testing whether it supports continued scenes and consistent views when revisiting earlier poses.
Then, we analyze several details of CASK to understand why it works well in practice.
\cref{sec:app_setup} provides details on the benchmarks, baselines, and implementation.
In specific, we show the following.
\vspace{0.02in}
\begin{itemize}
    \item CASK improves video understanding accuracy compared to baselines under the same KV budget (\cref{sec:main_results}).
    \item CASK improves video generation quality compared to baselines under the same KV budget (\cref{sec:generation}).
    \item CASK gives a better trade-off between performance and inference time, its substitution cost reflects the attention output change, and we analyze the effect of each component of the cost (\cref{sec:analysis}).
\end{itemize}

\subsection{Video understanding}\label{sec:main_results}

\paragraph{Benchmarks and evaluation.}
For streaming video understanding, we use StreamingBench \cite{lin2024streamingbench} and OVO-Bench \cite{niu2025ovobench}, where questions arrive during the video.
For StreamingBench, we use the real-time visual understanding data and report the accuracy of its three task groups: perception (Perc.), spatial and event understanding (S\&E), and reasoning and summarization (R\&S).
For OVO-Bench, we use the real-time visual perception (RT) and backward-tracing (BW) data and report the accuracy.
These streaming benchmarks are used to test how CASK performs when the cache is compressed online as the video arrives, before the questions about later or earlier content are known.

For offline video understanding, we use Video-MME \cite{fu2024videomme}, EgoSchema \cite{mangalam2023egoschema}, and LVBench \cite{wang2024lvbench}, where questions arrive after the video.
For Video-MME, we use 900 videos and 2,700 questions without subtitles and report short, medium, and long video accuracy and overall accuracy.
For EgoSchema, we report overall accuracy on the public 500-question dataset.
For LVBench, we report overall accuracy on 103 videos and 1,549 questions.
These offline benchmarks are used to test whether a question-agnostic cache remains useful when all questions are asked after the video.

\paragraph{Baseline methods.}

We compare CASK with four KV cache compression methods for video in both the streaming and offline settings: StreamMem \cite{yang2025streammem}, InfiniPot-V \cite{kim2025infinipotv}, HERMES \cite{zhang2026hermes}, and LiveVLM \cite{ning2026livevlm}.
These methods consider the signals described in \cref{sec:intro}, where (i) StreamMem and HERMES select KVs that receive high attention, (ii) InfiniPot-V combines temporal redundancy (i.e., the key similarity between frames) with value norms, and (iii) LiveVLM selects KVs that receive high attention from the latest visual tokens.
We also report the full cache (i.e., without compression) as a reference.

\paragraph{Implementation details.}

We use Qwen3-VL-8B-Instruct \cite{bai2025qwen3vl} with KV cache budgets of 1K, 2K, and 4K.
All methods encode the video in chunks of 16 frames and compress the cache to the same budget at every compression step.
Streaming videos are sampled at 1 fps, and offline videos at 4 fps if shorter than 3 min and at 0.5 fps otherwise, with at most 768 frames, following StreamMem \cite{yang2025streammem}.
The cache is compressed before the questions arrive, and all methods use the same greedy decoding.
Details on the practical selection algorithm of CASK including how the visual queries are sampled are given in \cref{sec:app_method}.

\paragraph{Main results.}

\Cref{fig:pareto} shows the accuracy of each method under various KV cache budgets.
CASK is the most accurate at every budget on Video-MME, EgoSchema, LVBench, and StreamingBench, which cover (i) short and long videos, (ii) egocentric videos, and (iii) streaming videos.
On Video-MME, CASK with half the KVs is still more accurate than every baseline, at 2K vs. 4K (64.07\% vs. 62.11\%) and at 0.5K vs. 1K (57.48\% vs. 54.74\%).
The improvement is the largest on Video-MME and LVBench, where CASK outperforms the strongest baseline by up to 5.9pp on Video-MME overall and 3.8pp on LVBench (see \cref{sec:app_experiments} for the detailed results).

On Video-MME and StreamingBench, the improvement grows as the budget decreases, which suggests that our substitution-based selection becomes more meaningful for a smaller cache.
Interestingly, CASK even outperforms the full cache on EgoSchema at 2K and 4K (70.60\% vs. 69.60\% at 4K) and on StreamingBench at every budget (82.57\% vs. 80.56\% at 2K).
We hypothesize that removing KVs that other KVs can substitute for also removes distracting near-duplicates, so the model can attend to the remaining unique frames.

On OVO-Bench, CASK is competitive with the baselines in real-time visual perception (RT), and in backward tracing (BW), reported in \cref{sec:app_experiments}, the main exception is hallucination detection, where every correct answer is ``Unable to answer.''
On these questions, every baseline is also less accurate at the 4K budget than at the 1K budget, and the full cache is the least accurate.
We hypothesize that when a person handles several objects, a cache that stores more distinct objects, as CASK does, leads the model to name one of these objects instead of answering ``Unable to answer.''
\Cref{sec:app_experiments} gives the full results.

\begin{table}[t]
\centering
\small
\caption{
\textbf{Video understanding performance on questions about past events, by the time the question is asked.}
All questions ask about past events in StreamingBench at a 2K KV cache budget, and Early, Middle, and Late denote when the question is asked in the video.
Bold and underline mark the best and second best.
}
\label{tab:long_history}
\begin{tabular}{lccc}
\toprule
When are questions asked? & Early & Middle & Late \\
\midrule
StreamMem \cite{yang2025streammem} & 81.03 & 78.65 & 76.74 \\
InfiniPot-V \cite{kim2025infinipotv} & \underline{83.59} & \underline{83.33} & 84.65 \\
HERMES \cite{zhang2026hermes} & 82.05 & \underline{83.33} & \underline{85.58} \\
LiveVLM \cite{ning2026livevlm} & \underline{83.59} & 82.29 & 85.12 \\
\oursrow\textbf{CASK} & \textbf{85.13} & \textbf{86.98} & \textbf{91.63} \\
\textit{vs. the best baseline} & \textit{+1.54} & \textit{+3.65} & \textit{+6.05} \\
\bottomrule
\end{tabular}
\end{table}

\paragraph{Detailed results on past events.}

\Cref{tab:long_history} shows detailed results on the questions about past events in StreamingBench (e.g., clip summarization, event understanding, etc).
We group these questions into Early, Middle, and Late by the time they are asked.
The boundaries, 141.33 and 334.67 sec, are the terciles of the question times over all questions in StreamingBench.
Notably, CASK is the most accurate, and its margin over the baselines grows from +1.54pp to +3.65pp and +6.05pp as the question is asked later.

These questions are difficult for a compressed cache, since information about an earlier event may need to survive many compression steps, even when it no longer appears in the frames that provide the visual queries.
As shown in \cref{sec:app_experiments}, a recent-window cache that stores only the KVs of the most recent frames under the same budget evicts every KV within two compression steps (i.e., two new chunks of frames), whereas CASK still retains some KVs after ten compression steps.

\subsection{Video generation}\label{sec:generation}

\paragraph{Benchmarks and evaluation.}

For video generation, we consider two settings, causal video continuation and an action-conditioned world model.
We use 70 real scene videos from DL3DV-10K \cite{ling2023dl3dv}, where the model observes the first 69 frames and generates the next 84 frames.
Then, we compare the 84 generated frames with the held-out real frames by PSNR, SSIM \cite{wang2004ssim}, and LPIPS \cite{zhang2018lpips}, and also report the mean of six VBench \cite{huang2023vbench} scores, which measures video quality without real frames, in \cref{sec:app_experiments}.
For the action-conditioned world model, we use 60 DL3DV-10K scenes and three action trajectories per scene, each starting from the first frame of the scene.
Each trajectory moves away from the start and then repeats the same actions in reverse, so that later frames revisit earlier poses.
We compare generated frames that revisit the same pose by PSNR, SSIM, and LPIPS, which measures whether the model generates consistent frames at an earlier pose.

\begin{figure*}[t]
\centering
\includegraphics[width=\linewidth]{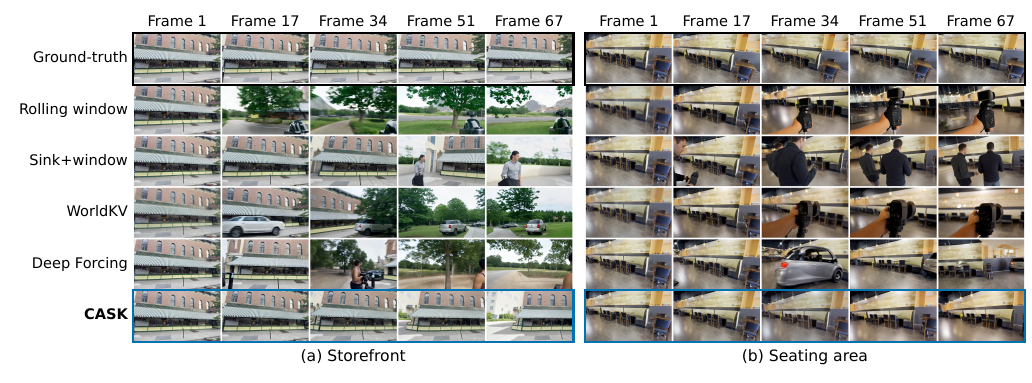}
\caption{
\textbf{Video generation examples.}
In causal video continuation, CASK retains the storefront in (a) and the seating area in (b), while the baselines mostly generate extra content absent from the real frames.
}
\label{fig:qualitative}
\end{figure*}

\paragraph{Baseline methods.}

For causal video continuation, we compare CASK with the rolling window of Self Forcing \cite{huang2025selfforcing}, a sink+window cache \cite{xiao2023streamingllm}, WorldKV \cite{yi2026worldkv}, and Deep Forcing \cite{yi2025deepforcing}.
For the action-conditioned world model, we compare CASK with the rolling window of Matrix-Game 2.0 \cite{he2025matrixgame2}, a sink+window cache \cite{xiao2023streamingllm}, WorldKV \cite{yi2026worldkv}, and StableWorld \cite{yang2026stableworld}.
Details are given in \cref{sec:app_setup}.

\paragraph{Implementation details.}
For causal video continuation, we use Self Forcing \cite{huang2025selfforcing} on Wan2.1-T2V-1.3B \cite{wan2025wan} at 480$\times$832 resolution with KV cache budgets of 9,360 (9K) and 18,720 (18K) KVs, which correspond to two and four blocks.
For the action-conditioned world model, we use Matrix-Game 2.0 \cite{he2025matrixgame2} at 352$\times$640 with KV cache budgets of 5,280 (5K) KVs, which is its default attention window of two blocks, and 10,560 (10K) KVs.
In both settings, the cache is compressed when each block of three latent frames is generated.

\begin{wrapfigure}{r}{0.35\linewidth}
\centering
\includegraphics[width=\linewidth]{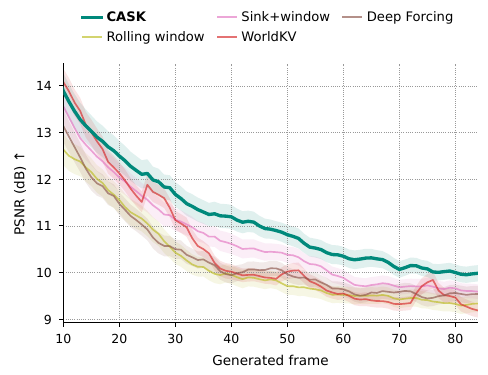}
\caption{
\textbf{Video generation quality on causal video continuation across frames.} PSNR (higher is better) to the reference video with Self Forcing, averaged over 70 scenes and KV cache budget of 18K.
The shaded bands are the standard errors.
}
\label{fig:gen_main}
\end{wrapfigure}

\paragraph{Results.}

As shown in \cref{fig:gen_main}, under the same budget, CASK achieves higher PSNR than the baselines over most generated frames.
\cref{sec:app_experiments} reports the other metrics, where CASK also outperforms the baselines in most settings.
At the 18K budget, CASK achieves higher PSNR and SSIM and lower LPIPS than all baselines, and at the 9K budget, it achieves the lowest LPIPS.
In the action-conditioned world model at the 10K budget, CASK generates frames that are more consistent when revisiting earlier poses than every baseline, with a PSNR of 11.24 against at most 11.00, and an SSIM of 0.294 against at most 0.283.
CASK also achieves the lowest LPIPS at the 5K budget.
The window-based methods choose the KVs to evict by the time of their frames, regardless of whether the remaining KVs can substitute for them.
In contrast, CASK jointly selects the retained KVs by the coverage objective, so a KV of an earlier block can remain, even if it is old, when it is not well-covered by other selected KVs (e.g., the KVs of the layout and objects that the continuation should still show).

We further provide two example generated scenes in \cref{fig:qualitative}.
In the first scene, CASK continues to show the storefront and its striped awning, while the other methods switch to park or people scenes.
In the second scene, the indoor seating area stays visible through frame 67 with CASK, while the other methods introduce a camera, people, or a car.
\Cref{sec:app_experiments} gives more examples.

\begin{figure}[t]
\centering
\begin{minipage}[t]{0.48\linewidth}
\centering
\includegraphics[width=\linewidth]{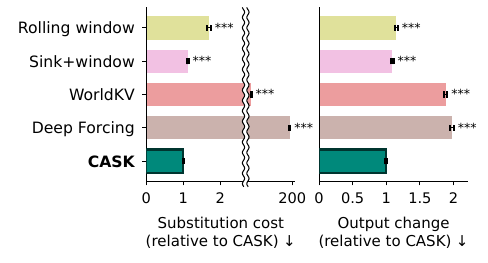}
\caption{
\textbf{CASK reduces substitution cost as well as attention output change.}
Substitution cost and attention output change of the KVs that each method evicts in causal video continuation (lower is better), averaged over 70 scenes with standard error.
Values are relative to CASK, which is set to 1.
*** marks $p<0.001$ against CASK (two-sided Wilcoxon signed-rank test).
}
\label{fig:gen_cost}
\end{minipage}\hfill
\begin{minipage}[t]{0.48\linewidth}
\centering
\includegraphics[width=\linewidth]{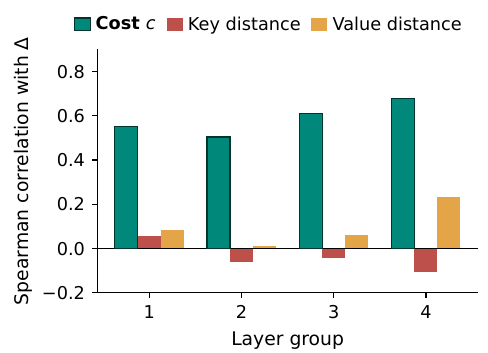}
\caption{
    \textbf{The substitution cost is positively correlated with the attention output change.}
    Spearman correlation between each measure and the attention output change $\Delta$ when one KV is replaced by its substitute, on StreamingBench.
    Layers are grouped into four by attention pattern, with these groups ordered by their earliest layer.
    Key distance and value distance denote $\|\mathbf k_i-\mathbf k_j\|^2$ and $\|\mathbf v_i-\mathbf v_j\|^2$, and $c$ denotes the substitution cost in \cref{eq:substitution_cost}.
    }
\label{fig:cost_vs_change}
\end{minipage}
\end{figure}

\subsection{Analysis}\label{sec:analysis}

The goal of this section is to understand how CASK behaves in practice.
We start by evaluating inference time, and then examine the substitution cost and the actual attention output change of each method.
We also analyze the correlation between the substitution cost and the attention output change, and several components of CASK.

\paragraph{Inference time.}

\begin{wrapfigure}{r}{0.42\linewidth}
\centering
\includegraphics[width=\linewidth]{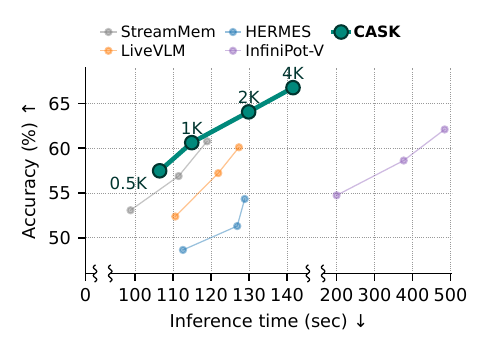}
\caption{
\textbf{Trade-off between inference time and accuracy.}
The points of each method correspond to the 1K, 2K, and 4K budgets, and CASK also shows the 0.5K budget.
}
\label{fig:time_pareto}
\end{wrapfigure}

First, we compare the inference time of CASK and the baselines.
We measure the time on six videos of different lengths (i.e., two each of short, medium, and long videos) in Video-MME.
As shown in \cref{fig:time_pareto}, CASK achieves a good trade-off between the inference time and accuracy (measured on the full data), as it is more accurate than the baselines at similar inference time.

\paragraph{Substitution cost of each method.}

To examine whether lower substitution costs correspond to smaller changes in the attention output induced by KV eviction, we compress the cache with each method in causal video continuation at the 9K budget, and measure two quantities for the KVs that each method evicts.
The first is the substitution cost, i.e., the total cost of substituting each evicted KV with its best retained KV, which is the objective that CASK minimizes in \cref{eq:selection}.
The second is the attention output change, i.e., the relative difference between the attention outputs of the next block's queries computed with the full candidate cache and with the compressed cache.

As shown in \cref{fig:gen_cost}, CASK has the lowest substitution cost, as expected, and also the smallest attention output change.
Since the next block attends to the retained cache when it is generated, a smaller change means that the retained KVs better preserve what the next block reads from the past frames.

\paragraph{Correlation with attention output change.}

We verify whether the substitution cost $c$ reflects the actual attention output change when one KV is replaced by another, using the Spearman correlation between the two over 12 StreamingBench videos (i.e., 1 means the same ranking and 0 means no monotonic relation).
As shown in \cref{sec:app_experiments}, the substitution cost has a median correlation between 0.50 and 0.68 across layer groups, while the key or value distance alone is only weakly (and sometimes negatively) correlated with the attention output change.
In every video, the correlation of $c$ is higher than that of both distances ($p<0.001$, two-sided Wilcoxon signed-rank test).
This supports the need for evaluating visual redundancy through the attention output rather than key or value distance alone.
As shown in \cref{sec:app_experiments}, the same KV replacement can rank differently under visual queries from different frames.
Thus, whether two KVs can substitute for one another depends on the visual context, even when their keys and values stay fixed.

\begin{table}[t]
\centering
\small
\caption{
\textbf{Ablation studies.} 
Accuracy (\%) on Video-MME at the 2K and 4K cache budgets and on StreamingBench at the 2K cache budget by changing components of CASK.
$\Delta\mathbf v:=\mathbf v_i-\mathbf v_j$ and $\Delta\mathbf k:=\mathbf k_i-\mathbf k_j$.
}
\label{tab:app_ablation}
\begin{tabular}{l|l|cc|c}
    \toprule
    \multirow{2}{*}{Variant} & \multirow{2}{*}{Compression rule} & \multicolumn{2}{c|}{Video-MME} & StreamingBench \\
    & & 2K $\uparrow$ & 4K $\uparrow$ & 2K $\uparrow$ \\
    \midrule
    \oursrow \textbf{CASK} & $\widetilde c(\mathbf x_i,\mathbf x_j) = w_i(\|\Delta\mathbf v\|^2+4M^2\|\Delta\mathbf k\|_{\mathbf S}^2)$ & 64.07 & 66.78 & 82.57 \\
    \midrule
    Uniform importance & $\bar w\,(\|\Delta\mathbf v\|^2+4M^2\|\Delta\mathbf k\|_{\mathbf S}^2)$ & 55.04 & 57.52 & 81.88 \\
    Attention mass only & top-$n$ by $w_i$ & 63.30 & 65.07 & 82.40 \\
    Isotropic query statistic & $w_i(\|\Delta\mathbf v\|^2+4M^2\,\tfrac{\operatorname{tr}(\mathbf S)}{d}\|\Delta\mathbf k\|^2)$ & 63.22 & 65.67 & 82.40 \\
    \bottomrule
\end{tabular}
\end{table}

\paragraph{Ablation studies.}\label{sec:ablations}

We validate each component of the substitution cost $c$ of CASK by removing the importance weight or the attention difference term.
We use the Video-MME dataset at the 2K budget for these ablation studies, and \cref{sec:app_experiments} gives the full results.
Each term of the cost follows from the bound, and every variant that changes a term is less accurate than CASK.
Specifically, removing the attention difference term gives 63.56\%, using uniform importance (the same $w_i$ for every candidate, i.e., the average of $w_i$ over candidates) gives 55.04\%, and selecting KVs by the average attention weight $w_i$ alone gives 63.30\%.
These results support considering both importance and substitution when selecting visual KVs. For example, repeated content across nearby frames can receive high attention at several positions, so selecting by attention alone can retain all of them, whereas CASK can retain one of them and spend the remaining budget on other content.

\section{Conclusion and Discussion}\label{sec:conclusion}

We proposed CASK, a video KV cache compression method that selects a compact set of KVs to cover the visual content accumulated across frames.
CASK defines a pairwise substitution cost from an upper bound on the first-order attention output change under the visual queries.
This cost evaluates redundancy across frames according to how the observed video attends to the cached content.
Based on this cost, CASK selects the KVs that maximize the coverage, i.e., minimize the sum of each candidate's lowest substitution cost among the selected KVs, and its approximations make the selection practical.

Our experiments show that, under the same KV cache budget, CASK mostly outperforms the baselines in both video understanding and generation.
In video understanding, CASK is the most accurate at every budget on Video-MME, EgoSchema, LVBench, and StreamingBench, and its gain is larger for a smaller cache and for questions about earlier events.
In video generation, CASK generates frames closer to the reference video in causal video continuation and more consistent frames when revisiting earlier poses in the action-conditioned world model.

CASK uses the visual queries at the compression step and does not use the question, since the question is often unknown when the cache is compressed (e.g., in streaming video).
When a later question asks about content that the current frames barely attend to, a KV that the question needs may still be evicted.
Studying how well the visual queries anticipate later questions or generated blocks would be an important next step.
Extending CASK to other world models (e.g., MiniWorld \cite{zhao2026miniworld}) and to looped transformers \cite{dehghani2019universal,giannou2023looped} is also a meaningful future work.

\phantomsection
\renewcommand{\doi}{doi: \begingroup \urlstyle{rm}\Url}
\makeatletter\let\NAT@bibsetnum\save@NAT@bibsetnum\let\@bibsetup\save@NAT@bibsetnum\NAT@openbibfalse\makeatother
\bibliographystyle{plainnat}
\bibliography{bib/main}

\begin{thebibliography}{79}
\providecommand{\natexlab}[1]{#1}
\providecommand{\url}[1]{\texttt{#1}}
\expandafter\ifx\csname urlstyle\endcsname\relax
  \providecommand{\doi}[1]{doi: #1}\else
  \providecommand{\doi}{doi: \begingroup \urlstyle{rm}\Url}\fi

\bibitem[Bai et~al.(2025{\natexlab{a}})Bai, Cai, Chen, Chen, Chen, Cheng,
  et~al.]{bai2025qwen3vl}
Shuai Bai, Yuxuan Cai, Ruizhe Chen, Keqin Chen, Xionghui Chen, Zesen Cheng,
  et~al.
\newblock {Qwen3-VL Technical Report}.
\newblock arXiv preprint arXiv:2511.21631, 2025{\natexlab{a}}.
\newblock URL \url{https://arxiv.org/abs/2511.21631}.

\bibitem[Bai et~al.(2025{\natexlab{b}})Bai, Chen, Liu, Wang, Ge, Song,
  et~al.]{bai2025qwen25vl}
Shuai Bai, Keqin Chen, Xuejing Liu, Jialin Wang, Wenbin Ge, Sibo Song, et~al.
\newblock {Qwen2.5-VL Technical Report}.
\newblock arXiv preprint arXiv:2502.13923, 2025{\natexlab{b}}.
\newblock URL \url{https://arxiv.org/abs/2502.13923}.

\bibitem[Brandon et~al.(2024)Brandon, Mishra, Nrusimha, Panda, and
  Ragan-Kelley]{brandon2024cla}
William Brandon, Mayank Mishra, Aniruddha Nrusimha, Rameswar Panda, and
  Jonathan Ragan-Kelley.
\newblock {Reducing Transformer Key-Value Cache Size with Cross-Layer
  Attention}.
\newblock In \emph{Advances in Neural Information Processing Systems
  (NeurIPS)}, 2024.

\bibitem[Cai et~al.(2026)Cai, Zhang, Liu, Lin, Zhang, Mo, Ma, Zheng, Huang,
  Liu, and Zhang]{cai2026focusedforcing}
Peiliang Cai, Evelyn Zhang, Jiacheng Liu, Hao Lin, Ruiqi Zhang, Weile Mo, Yue
  Ma, Shikang Zheng, Jiehang Huang, Dongrui Liu, and Linfeng Zhang.
\newblock Focused forcing: Content-aware per-frame {KV} selection for efficient
  autoregressive video diffusion.
\newblock In \emph{Advances in Neural Information Processing Systems
  (NeurIPS)}, 2026.
\newblock arXiv:2605.18346.

\bibitem[Cai et~al.(2025)Cai, Zhang, Gao, Liu, Li, Liu, Lu, Xiong, Dong, Hu,
  and Xiao]{cai2024pyramidkv}
Zefan Cai, Yichi Zhang, Bofei Gao, Yuliang Liu, Yucheng Li, Tianyu Liu, Keming
  Lu, Wayne Xiong, Yue Dong, Junjie Hu, and Wen Xiao.
\newblock {PyramidKV: Dynamic KV Cache Compression based on Pyramidal
  Information Funneling}.
\newblock In \emph{Conference on Language Modeling}, 2025.
\newblock URL \url{https://arxiv.org/abs/2406.02069}.

\bibitem[Chen et~al.(2024{\natexlab{a}})Chen, Lv, Wu, Lin, Song, Gao, Liu, Gao,
  Mao, and Shou]{chen2024videollmonline}
Joya Chen, Zhaoyang Lv, Shiwei Wu, Kevin~Qinghong Lin, Chenan Song, Difei Gao,
  Jia-Wei Liu, Ziteng Gao, Dongxing Mao, and Mike~Zheng Shou.
\newblock {VideoLLM-online: Online Video Large Language Model for Streaming
  Video}.
\newblock In \emph{Proceedings of the IEEE/CVF Conference on Computer Vision
  and Pattern Recognition}, pages 18407--18418, 2024{\natexlab{a}}.
\newblock \doi{10.1109/CVPR52733.2024.01742}.
\newblock URL
  \url{https://openaccess.thecvf.com/content/CVPR2024/html/Chen_VideoLLM-online_Online_Video_Large_Language_Model_for_Streaming_Video_CVPR_2024_paper.html}.

\bibitem[Chen et~al.(2024{\natexlab{b}})Chen, Zhao, Liu, Bai, Lin, Zhou, and
  Chang]{chen2024fastv}
Liang Chen, Haozhe Zhao, Tianyu Liu, Shuai Bai, Junyang Lin, Chang Zhou, and
  Baobao Chang.
\newblock {An Image is Worth 1/2 Tokens After Layer 2: Plug-and-Play Inference
  Acceleration for Large Vision-Language Models}.
\newblock In \emph{Proceedings of the European Conference on Computer Vision
  (ECCV)}, 2024{\natexlab{b}}.
\newblock \doi{10.1007/978-3-031-73004-7_2}.

\bibitem[Chen et~al.(2024{\natexlab{c}})Chen, Wang, Cao, Liu, Gao, Cui,
  et~al.]{chen2024internvl25}
Zhe Chen, Weiyun Wang, Yue Cao, Yangzhou Liu, Zhangwei Gao, Erfei Cui, et~al.
\newblock {Expanding Performance Boundaries of Open-Source Multimodal Models
  with Model, Data, and Test-Time Scaling}.
\newblock arXiv preprint arXiv:2412.05271, 2024{\natexlab{c}}.
\newblock URL \url{https://arxiv.org/abs/2412.05271}.

\bibitem[Cho et~al.(2026)Cho, Lee, Hayat, Hwang, Porikli, and
  Choi]{cho2026floc}
Janghoon Cho, Jungsoo Lee, Munawar Hayat, Kyuwoong Hwang, Fatih Porikli, and
  Sungha Choi.
\newblock {FLoC}: Facility location-based efficient visual token compression
  for long video understanding.
\newblock In \emph{International Conference on Learning Representations}, 2026.
\newblock arXiv:2511.00141.

\bibitem[Dao et~al.(2022)Dao, Fu, Ermon, Rudra, and
  R{\'e}]{dao2022flashattention}
Tri Dao, Daniel~Y. Fu, Stefano Ermon, Atri Rudra, and Christopher R{\'e}.
\newblock {FlashAttention}: Fast and memory-efficient exact attention with
  {IO}-awareness.
\newblock In \emph{Advances in Neural Information Processing Systems}, 2022.

\bibitem[Dehghani et~al.(2019)Dehghani, Gouws, Vinyals, Uszkoreit, and
  Kaiser]{dehghani2019universal}
Mostafa Dehghani, Stephan Gouws, Oriol Vinyals, Jakob Uszkoreit, and {\L}ukasz
  Kaiser.
\newblock {Universal Transformers}.
\newblock In \emph{International Conference on Learning Representations
  (ICLR)}, 2019.

\bibitem[Devoto et~al.(2025)Devoto, Jeblick, and
  J{\'e}gou]{devoto2025expectedattention}
Alessio Devoto, Maximilian Jeblick, and Simon J{\'e}gou.
\newblock {Expected Attention: KV Cache Compression by Estimating Attention
  from Future Queries Distribution}.
\newblock arXiv preprint arXiv:2510.00636, 2025.
\newblock URL \url{https://arxiv.org/abs/2510.00636v1}.

\bibitem[Feng et~al.(2026)Feng, Lv, Guo, Cao, Zhou, and
  Xie]{feng2025criticalkv}
Yuan Feng, Junlin Lv, Haoyu Guo, Yukun Cao, S.~Kevin Zhou, and Xike Xie.
\newblock {CriticalKV}: Optimizing {KV} cache eviction from an output
  perturbation perspective.
\newblock In \emph{Proceedings of the 43rd International Conference on Machine
  Learning}, volume 306 of \emph{Proceedings of Machine Learning Research},
  pages 30221--30246, 2026.
\newblock arXiv:2502.03805.

\bibitem[Fu et~al.(2025)Fu, Dai, Luo, Li, Ren, Zhang, Wang, Zhou, Shen, Zhang,
  Chen, Li, Lin, Zhao, Li, Xu, Zheng, Chen, Shan, He, and Sun]{fu2024videomme}
Chaoyou Fu, Yuhan Dai, Yongdong Luo, Lei Li, Shuhuai Ren, Renrui Zhang, Zihan
  Wang, Chenyu Zhou, Yunhang Shen, Mengdan Zhang, Peixian Chen, Yanwei Li,
  Shaohui Lin, Sirui Zhao, Ke~Li, Tong Xu, Xiawu Zheng, Enhong Chen, Caifeng
  Shan, Ran He, and Xing Sun.
\newblock {Video-MME: The First-Ever Comprehensive Evaluation Benchmark of
  Multi-modal LLMs in Video Analysis}.
\newblock In \emph{Proceedings of the IEEE/CVF Conference on Computer Vision
  and Pattern Recognition}, pages 24108--24118, 2025.
\newblock \doi{10.1109/CVPR52734.2025.02245}.

\bibitem[Giannou et~al.(2023)Giannou, Rajput, Sohn, Lee, Lee, and
  Papailiopoulos]{giannou2023looped}
Angeliki Giannou, Shashank Rajput, Jy-Yong Sohn, Kangwook Lee, Jason~D. Lee,
  and Dimitris Papailiopoulos.
\newblock {Looped Transformers as Programmable Computers}.
\newblock In \emph{Proceedings of the 40th International Conference on Machine
  Learning (ICML)}, volume 202 of \emph{PMLR}, pages 11398--11442, 2023.

\bibitem[Goel et~al.(2025)Goel, Park, Gagrani, Jones, Morse, Langston, Lee, and
  Lott]{goel2025caote}
Raghavv Goel, Junyoung Park, Mukul Gagrani, Dalton Jones, Matthew Morse, Harper
  Langston, Mingu Lee, and Chris Lott.
\newblock {CAOTE}: {KV} cache selection for {LLMs} via attention output
  error-based token eviction.
\newblock \emph{arXiv preprint arXiv:2504.14051}, 2025.

\bibitem[He et~al.(2025)He, Peng, Liu, Wang, Zhang, Cui, Kang, Jiang, An, Ren,
  Xu, Guo, Gong, Wu, Li, Song, Liu, Li, and Zhou]{he2025matrixgame2}
Xianglong He, Chunli Peng, Zexiang Liu, Boyang Wang, Yifan Zhang, Qi~Cui, Fei
  Kang, Biao Jiang, Mengyin An, Yangyang Ren, Baixin Xu, Hao-Xiang Guo,
  Kaixiong Gong, Size Wu, Wei Li, Xuchen Song, Yang Liu, Yangguang Li, and
  Yahui Zhou.
\newblock {Matrix-Game 2.0: An Open-Source, Real-Time, and Streaming
  Interactive World Model}.
\newblock arXiv preprint arXiv:2508.13009, 2025.

\bibitem[Huang et~al.(2025{\natexlab{a}})Huang, Zhou, and
  Han]{huang2024prunevid}
Xiaohu Huang, Hao Zhou, and Kai Han.
\newblock {PruneVid: Visual Token Pruning for Efficient Video Large Language
  Models}.
\newblock In \emph{Findings of the Association for Computational Linguistics:
  ACL 2025}, pages 19959--19973. Association for Computational Linguistics,
  2025{\natexlab{a}}.
\newblock \doi{10.18653/v1/2025.findings-acl.1024}.
\newblock URL \url{https://aclanthology.org/2025.findings-acl.1024/}.

\bibitem[Huang et~al.(2025{\natexlab{b}})Huang, Li, He, Zhou, and
  Shechtman]{huang2025selfforcing}
Xun Huang, Zhengqi Li, Guande He, Mingyuan Zhou, and Eli Shechtman.
\newblock Self forcing: Bridging the train-test gap in autoregressive video
  diffusion.
\newblock In \emph{Advances in Neural Information Processing Systems
  (NeurIPS)}, 2025{\natexlab{b}}.
\newblock arXiv:2506.08009.

\bibitem[Huang et~al.(2024)Huang, He, Yu, Zhang, Si, Jiang, Zhang, Wu, Jin,
  Chanpaisit, Wang, Chen, Wang, Lin, Qiao, and Liu]{huang2023vbench}
Ziqi Huang, Yinan He, Jiashuo Yu, Fan Zhang, Chenyang Si, Yuming Jiang, Yuanhan
  Zhang, Tianxing Wu, Qingyang Jin, Nattapol Chanpaisit, Yaohui Wang, Xinyuan
  Chen, Limin Wang, Dahua Lin, Yu~Qiao, and Ziwei Liu.
\newblock {VBench: Comprehensive Benchmark Suite for Video Generative Models}.
\newblock In \emph{Proceedings of the IEEE/CVF Conference on Computer Vision
  and Pattern Recognition (CVPR)}, pages 21807--21818, 2024.

\bibitem[Ji et~al.(2026)Ji, Zhong, Zhang, Yang, Jin, Qin, Luo, Mao, Liu, and
  Li]{ji2026forcingkv}
Yicheng Ji, Zhizhou Zhong, Jun Zhang, Qin Yang, XiTai Jin, Ying Qin, Wenhan
  Luo, Shuiyang Mao, Wei Liu, and Huan Li.
\newblock {Forcing-KV}: Hybrid {KV} cache compression for efficient
  autoregressive video diffusion models.
\newblock \emph{arXiv preprint arXiv:2605.09681}, 2026.

\bibitem[Kalamkar et~al.(2019)Kalamkar, Mudigere, Mellempudi, Das, Banerjee,
  Avancha, Vooturi, Jammalamadaka, Huang, Yuen, et~al.]{kalamkar2019bfloat16}
Dhiraj Kalamkar, Dheevatsa Mudigere, Naveen Mellempudi, Dipankar Das, Kunal
  Banerjee, Sasikanth Avancha, Dharma~Teja Vooturi, Nataraj Jammalamadaka,
  Jianyu Huang, Hector Yuen, et~al.
\newblock A study of {BFLOAT16} for deep learning training.
\newblock \emph{arXiv preprint arXiv:1905.12322}, 2019.

\bibitem[Kariv and Hakimi(1979)]{kariv1979pmedian}
O.~Kariv and S.~L. Hakimi.
\newblock An algorithmic approach to network location problems. {II}: The
  {$p$}-medians.
\newblock \emph{SIAM Journal on Applied Mathematics}, 37\penalty0 (3):\penalty0
  539--560, 1979.
\newblock \doi{10.1137/0137041}.

\bibitem[Keskar et~al.(2019)Keskar, McCann, Varshney, Xiong, and
  Socher]{keskar2019ctrl}
Nitish~Shirish Keskar, Bryan McCann, Lav~R. Varshney, Caiming Xiong, and
  Richard Socher.
\newblock {CTRL}: A conditional transformer language model for controllable
  generation.
\newblock \emph{arXiv preprint arXiv:1909.05858}, 2019.

\bibitem[Khalaf et~al.(2026)Khalaf, Shamshoum, Hodos, Sieradzki, and
  Schuster]{khalaf2026anchorkv}
Malik Khalaf, Yara Shamshoum, Nitzan Hodos, Yuval Sieradzki, and Assaf
  Schuster.
\newblock {AnchorKV: Anchor-Residual KV Cache Compression}, 2026.
\newblock URL \url{https://arxiv.org/abs/2608.02901}.

\bibitem[Kim et~al.(2025{\natexlab{a}})Kim, Kim, Kwon, Lee, Yun, and
  Song]{kim2025kvzip}
Jang-Hyun Kim, Jinuk Kim, Sangwoo Kwon, Jae~W. Lee, Sangdoo Yun, and Hyun~Oh
  Song.
\newblock {KVzip: Query-Agnostic KV Cache Compression with Context
  Reconstruction}.
\newblock In \emph{Advances in Neural Information Processing Systems},
  volume~38, 2025{\natexlab{a}}.
\newblock URL \url{https://arxiv.org/abs/2505.23416}.

\bibitem[Kim et~al.(2026{\natexlab{a}})Kim, Han, and Yun]{kim2026fastkvzip}
Jang-Hyun Kim, Dongyoon Han, and Sangdoo Yun.
\newblock {Fast KVzip: Efficient and Accurate LLM Inference with Gated KV
  Eviction}.
\newblock In \emph{Advances in Neural Information Processing Systems},
  2026{\natexlab{a}}.
\newblock URL \url{https://arxiv.org/abs/2601.17668}.

\bibitem[Kim et~al.(2025{\natexlab{b}})Kim, Shim, Choi, and
  Chang]{kim2025infinipotv}
Minsoo Kim, Kyuhong Shim, Jungwook Choi, and Simyung Chang.
\newblock {InfiniPot-V: Memory-Constrained KV Cache Compression for Streaming
  Video Understanding}.
\newblock In \emph{Advances in Neural Information Processing Systems},
  2025{\natexlab{b}}.
\newblock URL \url{https://arxiv.org/abs/2506.15745}.

\bibitem[Kim et~al.(2026{\natexlab{b}})Kim, Hu, Kuo, and
  Beerel]{kim2026memrope}
Youngrae Kim, Qixin Hu, C.-C.~Jay Kuo, and Peter~A. Beerel.
\newblock {MemRoPE: Training-Free Infinite Video Generation via Evolving Memory
  Tokens}.
\newblock arXiv preprint arXiv:2603.12513, 2026{\natexlab{b}}.
\newblock URL \url{https://arxiv.org/abs/2603.12513}.

\bibitem[Kumari et~al.(2024)Kumari, Wang, Zhou, Sarda, Rowe, and
  Bilmes]{kumari2024bumblebee}
Lilly Kumari, Shengjie Wang, Tianyi Zhou, Nikhil Sarda, Anthony Rowe, and Jeff
  Bilmes.
\newblock {BumbleBee: Dynamic KV-Cache Streaming Submodular Summarization for
  Infinite-Context Transformers}.
\newblock In \emph{First Conference on Language Modeling}, 2024.
\newblock URL \url{https://openreview.net/forum?id=8w0RApM5yG}.

\bibitem[Li et~al.(2025{\natexlab{a}})Li, Zhang, Guo, Zhang, Li, Zhang, Zhang,
  Zhang, Li, Liu, and Li]{li2024llavaonevision}
Bo~Li, Yuanhan Zhang, Dong Guo, Renrui Zhang, Feng Li, Hao Zhang, Kaichen
  Zhang, Peiyuan Zhang, Yanwei Li, Ziwei Liu, and Chunyuan Li.
\newblock {LLaVA-OneVision: Easy Visual Task Transfer}.
\newblock \emph{Transactions on Machine Learning Research}, 2025{\natexlab{a}}.
\newblock URL \url{https://openreview.net/forum?id=zKv8qULV6n}.

\bibitem[Li et~al.(2026)Li, Liu, Lin, and Chandraker]{li2026rollingsink}
Haodong Li, Shaoteng Liu, Zhe Lin, and Manmohan Chandraker.
\newblock {Rolling Sink: Bridging Limited-Horizon Training and Open-Ended
  Testing in Autoregressive Video Diffusion}.
\newblock arXiv preprint arXiv:2602.07775, 2026.
\newblock URL \url{https://arxiv.org/abs/2602.07775}.

\bibitem[Li et~al.(2025{\natexlab{b}})Li, Jin, and Zhang]{li2025graphkv}
Xuelin Li, Xiangqi Jin, and Linfeng Zhang.
\newblock {GraphKV: Breaking the Static Selection Paradigm with Graph-Based KV
  Cache Eviction}.
\newblock In \emph{Proceedings of the 2025 Conference on Empirical Methods in
  Natural Language Processing}, pages 21899--21909, 2025{\natexlab{b}}.
\newblock \doi{10.18653/v1/2025.emnlp-main.1112}.
\newblock URL \url{https://aclanthology.org/2025.emnlp-main.1112/}.

\bibitem[Li et~al.(2024)Li, Huang, Yang, Venkitesh, Locatelli, Ye, Cai, Lewis,
  and Chen]{li2024snapkv}
Yuhong Li, Yingbing Huang, Bowen Yang, Bharat Venkitesh, Acyr Locatelli,
  Hanchen Ye, Tianle Cai, Patrick Lewis, and Deming Chen.
\newblock {SnapKV: LLM Knows What You are Looking for Before Generation}.
\newblock In \emph{Advances in Neural Information Processing Systems},
  volume~37, 2024.
\newblock URL \url{https://arxiv.org/abs/2404.14469}.

\bibitem[Lin et~al.(2026)Lin, Geng, and Bourgeat]{lin2026echopress}
Jiawei Lin, Saibo Geng, and Thomas Bourgeat.
\newblock {EchoPress: Query-Agnostic KV Cache Pruning via Virtual Context
  Reconstruction}.
\newblock arXiv preprint arXiv:2610.00412, 2026.
\newblock URL \url{https://arxiv.org/abs/2610.00412v1}.

\bibitem[Lin et~al.(2024)Lin, Fang, Chen, Wan, Luo, Li, Liu, and
  Sun]{lin2024streamingbench}
Junming Lin, Zheng Fang, Chi Chen, Zihao Wan, Fuwen Luo, Peng Li, Yang Liu, and
  Maosong Sun.
\newblock {StreamingBench: Assessing the Gap for MLLMs to Achieve Streaming
  Video Understanding}.
\newblock arXiv preprint arXiv:2411.03628, 2024.
\newblock URL \url{https://arxiv.org/abs/2411.03628}.

\bibitem[Ling et~al.(2024)Ling, Sheng, Tu, Zhao, Xin, Wan, Yu, Guo, Yu, Lu, Li,
  Sun, Ashok, Mukherjee, Kang, Kong, Hua, Zhang, Benes, and
  Bera]{ling2023dl3dv}
Lu~Ling, Yichen Sheng, Zhi Tu, Wentian Zhao, Cheng Xin, Kun Wan, Lantao Yu,
  Qianyu Guo, Zixun Yu, Yawen Lu, Xuanmao Li, Xingpeng Sun, Rohan Ashok,
  Aniruddha Mukherjee, Hao Kang, Xiangrui Kong, Gang Hua, Tianyi Zhang, Bedrich
  Benes, and Aniket Bera.
\newblock {DL3DV-10K: A Large-Scale Scene Dataset for Deep Learning-based 3D
  Vision}.
\newblock In \emph{Proceedings of the IEEE/CVF Conference on Computer Vision
  and Pattern Recognition (CVPR)}, pages 22160--22169, 2024.

\bibitem[Liu et~al.(2024)Liu, Liu, Pan, He, Haffari, and
  Zhuang]{liu2024minicache}
Akide Liu, Jing Liu, Zizheng Pan, Yefei He, Gholamreza Haffari, and Bohan
  Zhuang.
\newblock {MiniCache: KV Cache Compression in Depth Dimension for Large
  Language Models}.
\newblock In \emph{Advances in Neural Information Processing Systems
  (NeurIPS)}, 2024.

\bibitem[Liu et~al.(2026)Liu, Hu, Xu, Shan, and Lu]{liu2025rollingforcing}
Kunhao Liu, Wenbo Hu, Jiale Xu, Ying Shan, and Shijian Lu.
\newblock {Rolling Forcing: Autoregressive Long Video Diffusion in Real Time}.
\newblock In \emph{International Conference on Learning Representations
  (ICLR)}, 2026.

\bibitem[Liu et~al.(2023)Liu, Desai, Liao, Wang, Xie, Xu, Kyrillidis, and
  Shrivastava]{liu2023scissorhands}
Zichang Liu, Aditya Desai, Fangshuo Liao, Weitao Wang, Victor Xie, Zhaozhuo Xu,
  Anastasios Kyrillidis, and Anshumali Shrivastava.
\newblock {Scissorhands: Exploiting the Persistence of Importance Hypothesis
  for LLM KV Cache Compression at Test Time}.
\newblock In \emph{Advances in Neural Information Processing Systems},
  volume~36, 2023.
\newblock URL \url{https://arxiv.org/abs/2305.17118}.

\bibitem[Luo et~al.(2026)Luo, Liu, Wang, Liu, Chen, Wang, Zhu, Gao, Hu, Sun,
  and Chen]{luo2026futureforcing}
Jiayi Luo, Qiyan Liu, Tengyang Wang, JunHao Liu, Jiayu Chen, Cong Wang, Hanxin
  Zhu, Chen Gao, Xiaobin Hu, Qingyun Sun, and Zhibo Chen.
\newblock Future forcing: Future-aware training-free {KV} cache policy for
  autoregressive video generation.
\newblock \emph{arXiv preprint arXiv:2605.30083}, 2026.

\bibitem[Mahdizadeh et~al.(2026)Mahdizadeh, Azadi, Li, He, and
  Sigal]{mahdizadeh2026cords}
Ailar Mahdizadeh, Puria Azadi, Muchen Li, Xiangteng He, and Leonid Sigal.
\newblock {CoRDS}: Coreset-based representative and diverse selection for
  streaming video understanding.
\newblock \emph{arXiv preprint arXiv:2605.14310}, 2026.

\bibitem[Mangalam et~al.(2023)Mangalam, Akshulakov, and
  Malik]{mangalam2023egoschema}
Karttikeya Mangalam, Raiymbek Akshulakov, and Jitendra Malik.
\newblock {EgoSchema: A Diagnostic Benchmark for Very Long-form Video Language
  Understanding}.
\newblock In \emph{Advances in Neural Information Processing Systems
  (NeurIPS)}, 2023.

\bibitem[Nemhauser et~al.(1978)Nemhauser, Wolsey, and
  Fisher]{nemhauser1978analysis}
George~L. Nemhauser, Laurence~A. Wolsey, and Marshall~L. Fisher.
\newblock An analysis of approximations for maximizing submodular set
  functions---{I}.
\newblock \emph{Mathematical Programming}, 14:\penalty0 265--294, 1978.
\newblock \doi{10.1007/BF01588971}.

\bibitem[Ning et~al.(2026)Ning, Liu, Jin, Li, Ding, Guo, and
  Zhao]{ning2026livevlm}
Zhenyu Ning, Guangda Liu, Qihao Jin, Chengwei Li, Wenchao Ding, Minyi Guo, and
  Jieru Zhao.
\newblock {LiveVLM: Efficient Online Video Understanding via Streaming-Oriented
  KV Cache and Retrieval}.
\newblock In \emph{Proceedings of the 63rd ACM/IEEE Design Automation
  Conference (DAC)}. ACM, 2026.
\newblock \doi{10.1145/3770743.3804012}.
\newblock URL \url{https://arxiv.org/abs/2505.15269v2}.

\bibitem[Niu et~al.(2025)Niu, Li, Miao, Ge, Zhou, He, Dong, Duan, Ding, Qian,
  Zhang, Zang, Cao, He, and Wang]{niu2025ovobench}
Junbo Niu, Yifei Li, Ziyang Miao, Chunjiang Ge, Yuanhang Zhou, Qihao He, Xiaoyi
  Dong, Haodong Duan, Shuangrui Ding, Rui Qian, Pan Zhang, Yuhang Zang, Yuhang
  Cao, Conghui He, and Jiaqi Wang.
\newblock {OVO-Bench: How Far is Your Video-LLMs from Real-World Online Video
  Understanding?}
\newblock In \emph{Proceedings of the IEEE/CVF Conference on Computer Vision
  and Pattern Recognition}, pages 18902--18913, 2025.
\newblock \doi{10.1109/CVPR52734.2025.01761}.
\newblock URL
  \url{https://openaccess.thecvf.com/content/CVPR2025/html/Niu_OVO-Bench_How_Far_is_Your_Video-LLMs_from_Real-World_Online_Video_CVPR_2025_paper.html}.

\bibitem[Pang et~al.(2026)Pang, Chatterjee, Sener, and Yao]{pang2026dscache}
Zhanzhong Pang, Dibyadip Chatterjee, Fadime Sener, and Angela Yao.
\newblock {Decouple and Cache: KV Cache Construction for Streaming Video
  Understanding}.
\newblock In \emph{Proceedings of the 43rd International Conference on Machine
  Learning}, volume 306 of \emph{Proceedings of Machine Learning Research},
  pages 96291--96306. PMLR, 2026.

\bibitem[Park and Jun(2009)]{park2009simple}
Hae-Sang Park and Chi-Hyuck Jun.
\newblock A simple and fast algorithm for {K}-medoids clustering.
\newblock \emph{Expert Systems with Applications}, 36\penalty0 (2):\penalty0
  3336--3341, 2009.
\newblock \doi{10.1016/j.eswa.2008.01.039}.

\bibitem[Park et~al.(2025)Park, Jones, Morse, Goel, Lee, and
  Lott]{park2025keydiff}
Junyoung Park, Dalton Jones, Matthew~J. Morse, Raghavv Goel, Mingu Lee, and
  Chris Lott.
\newblock {KeyDiff}: Key similarity-based {KV} cache eviction for long-context
  {LLM} inference in resource-constrained environments.
\newblock In \emph{Advances in Neural Information Processing Systems}, 2025.
\newblock arXiv:2504.15364.

\bibitem[Paszke et~al.(2019)Paszke, Gross, Massa, Lerer, Bradbury, Chanan,
  Killeen, Lin, Gimelshein, Antiga, et~al.]{paszke2019pytorch}
Adam Paszke, Sam Gross, Francisco Massa, Adam Lerer, James Bradbury, Gregory
  Chanan, Trevor Killeen, Zeming Lin, Natalia Gimelshein, Luca Antiga, et~al.
\newblock {PyTorch}: An imperative style, high-performance deep learning
  library.
\newblock In \emph{Advances in Neural Information Processing Systems}, 2019.

\bibitem[Sun et~al.(2026)Sun, Harn, He, and Qin]{sun2026minimalretention}
Libo Sun, Po-wei Harn, Peixiong He, and Xiao Qin.
\newblock {Minimal-Intervention KV Retention via Set-Conditioned Diversity}.
\newblock arXiv preprint arXiv:2605.14292, 2026.
\newblock URL \url{https://arxiv.org/abs/2605.14292v2}.

\bibitem[{Team Wan} et~al.(2025){Team Wan}, Wang, Ai, et~al.]{wan2025wan}
{Team Wan}, Ang Wang, Baole Ai, et~al.
\newblock Wan: Open and advanced large-scale video generative models.
\newblock \emph{arXiv preprint arXiv:2503.20314}, 2025.

\bibitem[Tian et~al.(2026)Tian, Wang, Peng, Yuan, Wang, Yi, Liu, Cui, and
  Yang]{tian2025keepkv}
Yuxuan Tian, Zihan Wang, Yebo Peng, Aomufei Yuan, Zhiming Wang, Bairen Yi, Xin
  Liu, Yong Cui, and Tong Yang.
\newblock {KeepKV}: Achieving periodic lossless {KV} cache compression for
  efficient {LLM} inference.
\newblock In \emph{Proceedings of the AAAI Conference on Artificial
  Intelligence}, volume~40, pages 33259--33267, 2026.
\newblock \doi{10.1609/aaai.v40i39.40611}.

\bibitem[Wan et~al.(2024)Wan, Wu, Liu, Huang, Zhu, Jin, Wang, and
  Yuan]{wan2024lookm}
Zhongwei Wan, Ziang Wu, Che Liu, Jinfa Huang, Zhihong Zhu, Peng Jin, Longyue
  Wang, and Li~Yuan.
\newblock {LOOK-M: Look-Once Optimization in KV Cache for Efficient Multimodal
  Long-Context Inference}.
\newblock In \emph{Findings of the Association for Computational Linguistics:
  EMNLP 2024}, pages 4065--4078. Association for Computational Linguistics,
  2024.
\newblock \doi{10.18653/v1/2024.findings-emnlp.235}.
\newblock URL \url{https://aclanthology.org/2024.findings-emnlp.235/}.

\bibitem[Wan et~al.(2025)Wan, Shen, Wang, Liu, Mai, and Zhang]{wan2025meda}
Zhongwei Wan, Hui Shen, Xin Wang, Che Liu, Zheda Mai, and Mi~Zhang.
\newblock {MEDA: Dynamic KV Cache Allocation for Efficient Multimodal
  Long-Context Inference}.
\newblock In \emph{Proceedings of the 2025 Conference of the Nations of the
  Americas Chapter of the Association for Computational Linguistics: Human
  Language Technologies (Volume 1: Long Papers)}, pages 2485--2497. Association
  for Computational Linguistics, 2025.
\newblock \doi{10.18653/v1/2025.naacl-long.125}.
\newblock URL \url{https://aclanthology.org/2025.naacl-long.125/}.

\bibitem[Wang et~al.(2025)Wang, He, Hong, Cheng, Zhang, Qi, Ding, Gu, Huang,
  Xu, Dong, and Tang]{wang2024lvbench}
Weihan Wang, Zehai He, Wenyi Hong, Yean Cheng, Xiaohan Zhang, Ji~Qi, Ming Ding,
  Xiaotao Gu, Shiyu Huang, Bin Xu, Yuxiao Dong, and Jie Tang.
\newblock {LVBench: An Extreme Long Video Understanding Benchmark}.
\newblock In \emph{Proceedings of the IEEE/CVF International Conference on
  Computer Vision (ICCV)}, pages 22958--22967, 2025.

\bibitem[Wang et~al.(2004)Wang, Bovik, Sheikh, and Simoncelli]{wang2004ssim}
Zhou Wang, Alan~C. Bovik, Hamid~R. Sheikh, and Eero~P. Simoncelli.
\newblock {Image Quality Assessment: From Error Visibility to Structural
  Similarity}.
\newblock \emph{IEEE Transactions on Image Processing}, 13\penalty0
  (4):\penalty0 600--612, 2004.

\bibitem[Wesch et~al.(2026)Wesch, Liu, and Niehues]{wesch2026kvsquared}
Johannes Wesch, Danni Liu, and Jan Niehues.
\newblock {KV$^2$: A Self-Refining KV Cache}.
\newblock arXiv preprint arXiv:2610.03198, 2026.
\newblock URL \url{https://arxiv.org/abs/2610.03198v2}.

\bibitem[Wu and Tu(2024)]{wu2024lckv}
Haoyi Wu and Kewei Tu.
\newblock {Layer-Condensed KV Cache for Efficient Inference of Large Language
  Models}.
\newblock In \emph{Proceedings of the 62nd Annual Meeting of the Association
  for Computational Linguistics (Volume 1: Long Papers)}, pages 11175--11188,
  2024.
\newblock \doi{10.18653/v1/2024.acl-long.602}.

\bibitem[Xiao et~al.(2024)Xiao, Tian, Chen, Han, and
  Lewis]{xiao2023streamingllm}
Guangxuan Xiao, Yuandong Tian, Beidi Chen, Song Han, and Mike Lewis.
\newblock {Efficient Streaming Language Models with Attention Sinks}.
\newblock In \emph{International Conference on Learning Representations}, 2024.
\newblock URL \url{https://arxiv.org/abs/2309.17453}.

\bibitem[Xiao et~al.(2019)Xiao, Li, Zhu, Yu, and Liu]{xiao2019sharing}
Tong Xiao, Yinqiao Li, Jingbo Zhu, Zhengtao Yu, and Tongran Liu.
\newblock {Sharing Attention Weights for Fast Transformer}.
\newblock In \emph{Proceedings of the International Joint Conference on
  Artificial Intelligence (IJCAI)}, pages 5292--5298, 2019.
\newblock \doi{10.24963/ijcai.2019/735}.

\bibitem[Xu et~al.(2026)Xu, Xiao, Chen, He, Peng, Lu, and
  Han]{xu2026streamingvlm}
Ruyi Xu, Guangxuan Xiao, Yukang Chen, Liuning He, Kelly Peng, Yao Lu, and Song
  Han.
\newblock {StreamingVLM: Real-Time Understanding for Infinite Video Streams}.
\newblock In \emph{International Conference on Learning Representations
  (ICLR)}, 2026.

\bibitem[Yang et~al.(2025{\natexlab{a}})Yang, Chen, Tian, Wang, Li, Yu, and
  Jia]{yang2024visionzip}
Senqiao Yang, Yukang Chen, Zhuotao Tian, Chengyao Wang, Jingyao Li, Bei Yu, and
  Jiaya Jia.
\newblock {VisionZip: Longer is Better but Not Necessary in Vision Language
  Models}.
\newblock In \emph{Proceedings of the IEEE/CVF Conference on Computer Vision
  and Pattern Recognition (CVPR)}, pages 19792--19802, 2025{\natexlab{a}}.

\bibitem[Yang et~al.(2026{\natexlab{a}})Yang, Huang, Chu, Xiao, Zhao, Wang, Li,
  Xie, Chen, Lu, Han, and Chen]{yang2025longlive}
Shuai Yang, Wei Huang, Ruihang Chu, Yicheng Xiao, Yuyang Zhao, Xianbang Wang,
  Muyang Li, Enze Xie, Yingcong Chen, Yao Lu, Song Han, and Yukang Chen.
\newblock {LongLive: Real-time Interactive Long Video Generation}.
\newblock In \emph{International Conference on Learning Representations
  (ICLR)}, 2026{\natexlab{a}}.

\bibitem[Yang et~al.(2025{\natexlab{b}})Yang, Zhao, Shukla, Singh, Mishra,
  Zhang, and Ren]{yang2025streammem}
Yanlai Yang, Zhuokai Zhao, Satya~Narayan Shukla, Aashu Singh, Shlok~Kumar
  Mishra, Lizhu Zhang, and Mengye Ren.
\newblock {StreamMem: Query-Agnostic KV Cache Memory for Streaming Video
  Understanding}.
\newblock arXiv preprint arXiv:2508.15717, 2025{\natexlab{b}}.
\newblock URL \url{https://arxiv.org/abs/2508.15717}.

\bibitem[Yang et~al.(2026{\natexlab{b}})Yang, Lv, Zeng, Pan, Wang, Lyu, Yang,
  Yin, Li, Lyu, Liu, and Si]{yang2026stableworld}
Ying Yang, Zhengyao Lv, Yujia Zeng, Tianlin Pan, Haofan Wang, Yueming Lyu,
  Binxin Yang, Hubery Yin, Chen Li, Jing Lyu, Ziwei Liu, and Chenyang Si.
\newblock {StableWorld: Towards Stable and Consistent Long Interactive Video
  Generation}.
\newblock arXiv preprint arXiv:2601.15281, 2026{\natexlab{b}}.
\newblock URL \url{https://arxiv.org/abs/2601.15281}.

\bibitem[Yesiltepe et~al.(2026)Yesiltepe, Meral, Akan, Oktay, and
  Yanardag]{yesiltepe2025infinityrope}
Hidir Yesiltepe, Tuna Han~Salih Meral, Adil~Kaan Akan, Kaan Oktay, and Pinar
  Yanardag.
\newblock {Infinity-RoPE: Action-Controllable Infinite Video Generation Emerges
  From Autoregressive Self-Rollout}.
\newblock In \emph{Proceedings of the IEEE/CVF Conference on Computer Vision
  and Pattern Recognition (CVPR)}, 2026.

\bibitem[Yi et~al.(2026{\natexlab{a}})Yi, Jang, Cho, Nam, Yoon, and
  Kim]{yi2025deepforcing}
Jung Yi, Wooseok Jang, Paul~Hyunbin Cho, Jisu Nam, Heeji Yoon, and Seungryong
  Kim.
\newblock {Deep Forcing: Training-Free Long Video Generation with Deep Sink and
  Participative Compression}.
\newblock In \emph{Proceedings of the 43rd International Conference on Machine
  Learning (ICML)}, 2026{\natexlab{a}}.

\bibitem[Yi et~al.(2026{\natexlab{b}})Yi, Kim, Cho, Jang, Yun, and
  Kim]{yi2026worldkv}
Jung Yi, Minjae Kim, Paul~Hyunbin Cho, Wooseok Jang, Sangdoo Yun, and
  Seungryong Kim.
\newblock {WorldKV: Efficient World Memory with World Retrieval and
  Compression}.
\newblock arXiv preprint arXiv:2605.22718, 2026{\natexlab{b}}.
\newblock URL \url{https://arxiv.org/abs/2605.22718}.

\bibitem[Yin et~al.(2025)Yin, Zhang, Zhang, Freeman, Durand, Shechtman, and
  Huang]{yin2025causvid}
Tianwei Yin, Qiang Zhang, Richard Zhang, William~T. Freeman, Fredo Durand, Eli
  Shechtman, and Xun Huang.
\newblock {From Slow Bidirectional to Fast Autoregressive Video Diffusion
  Models}.
\newblock In \emph{Proceedings of the IEEE/CVF Conference on Computer Vision
  and Pattern Recognition (CVPR)}, pages 22963--22974, 2025.

\bibitem[Zhang et~al.(2025)Zhang, Wang, Tang, Liu, Feng, and
  Jin]{zhang2024flashvstream}
Haoji Zhang, Yiqin Wang, Yansong Tang, Yong Liu, Jiashi Feng, and Xiaojie Jin.
\newblock {Flash-VStream: Efficient Real-Time Understanding for Long Video
  Streams}.
\newblock In \emph{Proceedings of the IEEE/CVF International Conference on
  Computer Vision}, pages 21059--21069, 2025.
\newblock URL
  \url{https://openaccess.thecvf.com/content/ICCV2025/html/Zhang_Flash-VStream_Efficient_Real-Time_Understanding_for_Long_Video_Streams_ICCV_2025_paper.html}.

\bibitem[Zhang et~al.(2026)Zhang, Yang, Fu, Ng, and Qiu]{zhang2026hermes}
Haowei Zhang, Shudong Yang, Jinlan Fu, See-Kiong Ng, and Xipeng Qiu.
\newblock {HERMES: KV Cache as Hierarchical Memory for Efficient Streaming
  Video Understanding}.
\newblock In \emph{Proceedings of the 64th Annual Meeting of the Association
  for Computational Linguistics (Volume 1: Long Papers)}, pages 8411--8430.
  Association for Computational Linguistics, 2026.
\newblock URL \url{https://aclanthology.org/2026.acl-long.381/}.

\bibitem[Zhang et~al.(2018)Zhang, Isola, Efros, Shechtman, and
  Wang]{zhang2018lpips}
Richard Zhang, Phillip Isola, Alexei~A. Efros, Eli Shechtman, and Oliver Wang.
\newblock {The Unreasonable Effectiveness of Deep Features as a Perceptual
  Metric}.
\newblock In \emph{Proceedings of the IEEE/CVF Conference on Computer Vision
  and Pattern Recognition (CVPR)}, 2018.

\bibitem[Zhang et~al.(2024)Zhang, Du, Luo, Zhong, Zhang, Liu, and
  Ji]{zhang2024cam}
Yuxin Zhang, Yuxuan Du, Gen Luo, Yunshan Zhong, Zhenyu Zhang, Shiwei Liu, and
  Rongrong Ji.
\newblock {CaM: Cache Merging for Memory-efficient LLMs Inference}.
\newblock In \emph{Proceedings of the 41st International Conference on Machine
  Learning}, volume 235 of \emph{Proceedings of Machine Learning Research},
  pages 58840--58850. PMLR, 2024.
\newblock URL \url{https://proceedings.mlr.press/v235/zhang24n.html}.

\bibitem[Zhang et~al.(2023)Zhang, Sheng, Zhou, Chen, Zheng, Cai, Song, Tian,
  R{\'e}, Barrett, Wang, and Chen]{zhang2023h2o}
Zhenyu Zhang, Ying Sheng, Tianyi Zhou, Tianlong Chen, Lianmin Zheng, Ruisi Cai,
  Zhao Song, Yuandong Tian, Christopher R{\'e}, Clark Barrett, Zhangyang Wang,
  and Beidi Chen.
\newblock {H$_2$O: Heavy-Hitter Oracle for Efficient Generative Inference of
  Large Language Models}.
\newblock In \emph{Advances in Neural Information Processing Systems},
  volume~36, pages 34661--34710, 2023.
\newblock URL \url{https://arxiv.org/abs/2306.14048}.

\bibitem[Zhao et~al.(2026)Zhao, Zheng, Guo, Yan, Zhang, and
  Chen]{zhao2026miniworld}
Yian Zhao, Ruochong Zheng, Hongcan Guo, Yu~Yan, Jian Zhang, and Jie Chen.
\newblock {MiniWorld: Democratizing the Training of Video World Models from
  Scratch}.
\newblock arXiv preprint arXiv:2608.01127, 2026.

\bibitem[Zhu et~al.(2026)Zhu, Zhao, He, Su, Li, and Zhu]{zhu2026causalforcing}
Hongzhou Zhu, Min Zhao, Guande He, Hang Su, Chongxuan Li, and Jun Zhu.
\newblock Causal forcing: Autoregressive diffusion distillation done right for
  high-quality real-time interactive video generation.
\newblock In \emph{Proceedings of the 43rd International Conference on Machine
  Learning (ICML)}, 2026.
\newblock arXiv:2602.02214.

\bibitem[Zhu et~al.(2025)Zhu, Wang, Chen, Liu, Ye, Gu,
  et~al.]{zhu2025internvl3}
Jinguo Zhu, Weiyun Wang, Zhe Chen, Zhaoyang Liu, Shenglong Ye, Lixin Gu, et~al.
\newblock {InternVL3: Exploring Advanced Training and Test-Time Recipes for
  Open-Source Multimodal Models}.
\newblock arXiv preprint arXiv:2504.10479, 2025.
\newblock URL \url{https://arxiv.org/abs/2504.10479}.

\bibitem[Zweiger et~al.(2026)Zweiger, Fu, Guo, and
  Kim]{zweiger2026attentionmatching}
Adam Zweiger, Xinghong Fu, Han Guo, and Yoon Kim.
\newblock {Fast KV Compaction via Attention Matching}.
\newblock In \emph{Proceedings of the 43rd International Conference on Machine
  Learning}, volume 306 of \emph{Proceedings of Machine Learning Research},
  pages 169210--169239. PMLR, 2026.
\newblock URL \url{https://arxiv.org/abs/2602.16284}.

\end{thebibliography}

\clearpage
\begin{appendix}
\raggedbottom
\setlength{\intextsep}{8pt plus 2pt minus 2pt}
\setlist[itemize]{leftmargin=1.5em,topsep=0pt,partopsep=0pt,itemsep=0pt,parsep=0pt}

\section{Method Details}\label{sec:app_method}

\subsection{Theoretical analyses}\label{sec:substitution_derivation}

\paragraph{From KV substitution to the substitution cost.}

For a fixed query, substituting $\mathbf x_j$ for $\mathbf x_i$ changes both the value and the attention weights through the key at that position.
For KVs $\mathbf x_i=(\mathbf k_i,\mathbf v_i)$ and $\mathbf x_j=(\mathbf k_j,\mathbf v_j)$, define $\mathbf x_i(t) := (1-t)\mathbf x_i+t\mathbf x_j$ for $0\leq t\leq1$.
For each of the $m$ fixed visual queries $\mathbf q_\ell$, let $\mathbf y(\mathbf q_\ell;t)$ be the attention output with $\mathbf x_i(t)$ in position $i,$ while all other KVs fixed.
Let $\dot{\mathbf y}_{\mathbf x_i\to\mathbf x_j}(\mathbf q_\ell)=\left.\frac{d}{dt}\mathbf y(\mathbf q_\ell;t)\right|_{t=0^+}$ be the first-order attention output change induced by the substitution.
Let $\bar{\mathbf v}$ be the mean of all values, $M=\max_u\|\mathbf v_u-\bar{\mathbf v}\|_2$ be the value radius, and $d$ be the key dimension defined in \cref{eq:substitution_cost}.

\begin{proposition}[Substitution cost as an upper bound on the attention output change]
    The first-order attention output change $\dot{\mathbf y}_{\mathbf x_i\to\mathbf x_j}(\mathbf q_\ell)$ satisfies
    $
    \frac1m\sum_{\ell=1}^{m}\|\dot{\mathbf y}_{\mathbf x_i\to\mathbf x_j}(\mathbf q_\ell)\|_2^2 \leq 2c(\mathbf x_i,\mathbf x_j).
    $
\end{proposition}
\begin{proof}
    For a query $\mathbf q$, write $a_i$ for its attention weight at position $i$ at $t=0$, $\mathbf y=\mathbf y(\mathbf q;0)$, and $s=\mathbf q^\top(\mathbf k_j-\mathbf k_i)/\sqrt d.$
    Differentiating the softmax gives $\dot{\mathbf y}=a_i[(\mathbf v_j-\mathbf v_i)+s(\mathbf v_i-\mathbf y)]$.
    For $a_i>0$, both $\mathbf v_i$ and the attention output lie within distance $M$ of $\bar{\mathbf v}$, since the output is a convex combination of attended values.
    Thus $\|\mathbf v_i-\mathbf y\|_2\leq 2M$.
    By taking the square and using $\|u+v\|_2^2\leq2\|u\|_2^2+2\|v\|_2^2$ and $a_i^2\leq a_i$, and then averaging over the queries, we have the desired result.
\end{proof}

\paragraph{Bounded error of the factorized cost.}\label{sec:factorization}

For efficiency, we replace the substitution cost $c$ with the factorized cost $\widetilde c,$ by replacing the attention-weighted matrix $\mathbf S_i$ in \cref{eq:substitution_cost} with the shared query second moment $\mathbf S=\frac{1}{md}\sum_{\ell=1}^{m}\mathbf q_\ell\mathbf q_\ell^\top$.
For a nonempty set $\mathcal J$ of selected KVs, let $F_c(\mathcal J)=\sum_i\min_{\mathbf x_j\in\mathcal J}c(\mathbf x_i,\mathbf x_j)$ and define $F_{\widetilde c}(\mathcal J)$ with $\widetilde c$ in place of $c$.
Let $K=\max_i\|\mathbf k_i\|_2$ and $Q=\max_\ell\|\mathbf q_\ell\|_2^2/d.$

\begin{theorem}[Factorization error]\label{thm:factorization_error}
    For any set of selected KVs $\mathcal{J}$,
    it holds that $|F_c(\mathcal J)-F_{\widetilde c}(\mathcal J)|\leq 16M^2K^2Q$.
\end{theorem}

\begin{proof}
    Write $w_i = \frac{1}{m} \sum_\ell a_i(\mathbf q_\ell)$ for the mean attention weight of candidate $i$.
    The value terms cancel, and the two query second moments have eigenvalues in $[0,Q]$, so $\|\mathbf S_i-\mathbf S\|_2\leq Q$.
    With $\|\mathbf k_j-\mathbf k_i\|_2\leq 2K$, the difference of the key terms is at most $16M^2K^2Qw_i$ in absolute value.
    Taking a minimum over substitutes preserves this error bound for each candidate.
    Since the attention weights over candidates sum to at most one for each query and $\sum_i w_i\leq1$, we get the desired result.
\end{proof}

The bound depends only on the sizes of the value, key, and query vectors through $M$, $K$, and $Q$, and does not depend on the number of candidates $N$ or the number of visual queries $m.$
Thus, the error of the factorized cost does not grow with the number of candidates, whenever these vectors are bounded.
Let $\widetilde{\mathcal J}$ and $\mathcal J^\star$ minimize $F_{\widetilde c}$ and $F_c$, respectively, over all selections of a fixed budget.
Applying the bound once to each of the two selections gives $F_c(\widetilde{\mathcal J})\le F_{\widetilde c}(\widetilde{\mathcal J})+16M^2K^2Q\le F_{\widetilde c}(\mathcal J^\star)+16M^2K^2Q\le F_c(\mathcal J^\star)+32M^2K^2Q$, where the second inequality holds because $\widetilde{\mathcal J}$ minimizes $F_{\widetilde c}$.
Thus, the selection with the factorized cost has an exact cost at most $32M^2K^2Q$ above the minimum of $F_c$.

\paragraph{From substitution cost to coverage.}\label{sec:app_guarantees}

For the substitution costs $C_{ji}=c(\mathbf x_i,\mathbf x_j)$, write $\bar c_i=\max_j C_{ji}$.
Let $\mathcal R$ be the index set of the KVs that CASK selects in addition to the protected positions $\mathcal P$ (\cref{sec:app_approx_selection}), so that the compressed cache is $\mathcal J=\mathcal P\cup\mathcal R$.
The coverage is defined as $\mathrm{Cov}(\mathcal R)=\sum_i \mathrm{Cov}_i(\mathcal R)$, where $\mathrm{Cov}_i(\mathcal R)=\max_{j\in\mathcal R}(\bar c_i-C_{ji})$ for $\mathcal R\ne\varnothing$ and $\mathrm{Cov}_i(\varnothing)=0$.
Given $N$ candidates and a budget of $b$ KVs ($1\le b\le N$), let $\mathcal R_b$ be the set obtained by starting with the empty set and adding one KV with the largest marginal gain at each of $b$ steps.

\begin{proposition}[Selection guarantee]
    For the substitution costs $C_{ji}\ge0$ of the $N$ candidates at a compression step, the coverage $\mathrm{Cov}$ is monotone and submodular, and the KVs $\mathcal R_b$ selected by the greedy rule satisfy $\mathrm{Cov}(\mathcal R_b)\ge(1-1/e)\max_{|\mathcal R|=b} \mathrm{Cov}(\mathcal R)$.
\end{proposition}

\begin{proof}
    For candidate $i$, adding $j$ increases coverage by $\max\{0,\bar c_i-C_{ji}-\mathrm{Cov}_i(\mathcal R)\}$.
    This gain is nonnegative and cannot increase as $\mathcal R$ grows.
    Summing over candidates gives monotonicity and submodularity, and the sequential greedy bound follows from $\mathrm{Cov}(\varnothing)=0$ and the result of \cite{nemhauser1978analysis}.
\end{proof}

In practice, we add a set $\mathcal S$ of new KVs to the current selected set $\mathcal R$  and compute the coverage gain of each KV in $\mathcal S$ with respect to $\mathcal R$.
Let $g_{ij}=\mathrm{Cov}_i(\mathcal R\cup\{j\})-\mathrm{Cov}_i(\mathcal R)$ be the gain for KV $i$ when only KV $j$ is added.
Since each KV is substituted by its best substitute, the gain from adding $\mathcal S$ is $\mathrm{Cov}(\mathcal R\cup\mathcal S)-\mathrm{Cov}(\mathcal R)=\sum_i\max_{j\in\mathcal S}g_{ij}.$
The gains of the KVs in $\mathcal S$ add up exactly when at most one KV in $\mathcal S$ improves the substitute of each KV $i$.
When the gains add up and the KVs in $\mathcal S$ have the largest gains among all candidates, adding $\mathcal S$ equals $|\mathcal S|$ greedy steps, and the guarantee of $1-1/e$ holds.
Then, the refinement preserves the coverage gain, because we accept a proposed set only if it decreases the objective.

\subsection{Algorithm details}\label{sec:app_impl}

\paragraph{Candidates and the substitution cost.}\label{sec:streaming_update}

At each compression step, we form the candidate set $\mathcal F$ from the current cache and the incoming KVs.
For each KV head, we sample at most $q$ visual queries from the observed context.
If fewer are available, we use them all.
For streaming videos, we take uniformly spaced queries from the incoming chunk.
For offline videos, we sample them from all visual tokens observed so far and store them in a GPU buffer, so earlier frames need no additional forward pass.
We divide the layers into $G$ groups by the similarity of their attention distributions and compute a cost matrix for each group.
For each KV head in a group, we average the attention logits across layers before applying softmax and share the query second moment across layers.
We normalize the values by their layer root mean square (RMS) norm, concatenate the features across layers in the group, and project them onto the leading $r$ directions of their attention-weighted covariance.
Compared with the sum of the substitution costs over the layers in \cref{sec:efficient_selection}, this uses one attention weight and one query second moment per group, which approximates those of the layers in the group.

\paragraph{Selection and refinement.}\label{sec:app_approx_selection}

We assume that the protected positions $\mathcal P\subseteq\mathcal F,$ such as the positions of the system prompt, are pre-defined and included in the cache budget $n$, so we select $b=n-|\mathcal P|$ KVs from the remaining candidates $\mathcal U=\mathcal F\setminus\mathcal P$.
For each group, we initialize $\mathcal R$, the set of KVs selected to substitute for the other candidates, with a weighted medoid of $\mathcal U$.
In each round, $\varepsilon \in (0,1)$ controls the size of the candidate samples for gain evaluation, and $k$ is the maximum number of selected KVs added.
During refinement, we assign each free candidate to its lowest-cost selected KV.
The candidate nearest to each cluster's weighted centroid in the projected space is its proposed selected KV.
We run at most $T$ refinement iterations and accept a proposed set only if it lowers the objective by a relative amount greater than $\tau$.
The layers in a group share the positions in $\mathcal J=\mathcal P\cup\mathcal R$ and gather their original KVs at those positions.
The query sampling rules and parameter values used in our experiments are given in \cref{sec:cask_understanding,sec:cask_generation}.
\Cref{alg:selection} gives the CASK algorithm described in \cref{sec:efficient_selection}.

\begin{algorithm}[h!]
\small
    \caption{CASK}
    \label{alg:selection}
    \begin{algorithmic}[1]
    \Require Candidates $\mathcal F$, protected positions $\mathcal P$, budget $n$, visual queries
    \Require The maximum number of visual queries $q$, group count $G$, projection rank $r$, greedy block size $k$, candidate sampling parameter $\varepsilon$, maximum refinement iterations $T$, relative decrease threshold $\tau$
    \If{$|\mathcal F|\leq n$}
    \State \Return the original cache
    \EndIf
    \State Set $\mathcal U\gets\mathcal F\setminus\mathcal P$ and $b\gets n-|\mathcal P|$ \hfill \textcolor{gray}{\small\# the number of KVs to select}
    \If{$b=0$}
    \State \Return original KVs at $\mathcal P$
    \EndIf
    \State Sample up to $q$ visual queries per KV head from the observed context (\cref{sec:streaming_update})
    \State At the first compression step, form $G$ layer groups and fit rank-$r$ projection bases \hfill \textcolor{gray}{\small\# reused at later steps}
    \For{each layer group}
    \State Compute current query statistics, projected features, and cost matrix $\mathbf C$ \hfill \textcolor{gray}{\small\# factorized cost}
    \State Initialize $\mathcal R$ with a weighted medoid in $\mathcal U$ \hfill \textcolor{gray}{\small\# initial selected KVs}
    \While{$|\mathcal R|<b$}
    \State Sample disjoint subsets of at most $\lceil |\mathcal U| / (b-1) \ln (1 / \varepsilon) \rceil$ candidates each \hfill \textcolor{gray}{\small\# stochastic greedy}
    \State Add up to $\min(k,b-|\mathcal R|)$ candidates according to marginal gain \hfill \textcolor{gray}{\small\# largest coverage gains}
    \EndWhile
    \State Refine for at most $T$ iterations, stopping when the relative decrease is at most $\tau$ \hfill 
    \State Set $\mathcal J\gets\mathcal P\cup\mathcal R$ \hfill \textcolor{gray}{\small\# $n$ selected KVs}
    \State Gather the original KVs at positions $\mathcal J$ \hfill \textcolor{gray}{\small\# shared by the layers in the group}
    \EndFor
    \State \Return the selected cache
    \end{algorithmic}
\end{algorithm}

\section{Details on the Experimental Setting}\label{sec:app_setup}

\subsection{Video understanding}\label{sec:app_understanding_setup}

\paragraph{Benchmarks and evaluation.}\label{sec:benchmarks}

For the experiments in \cref{sec:main_results}, we use two streaming and three offline long-video benchmarks with multiple-choice questions.
We report question answering accuracy and an answer that cannot be mapped to an option is considered incorrect.
\begin{itemize}
        \item StreamingBench \cite{lin2024streamingbench}: 499 videos and 2,495 questions from the Real-Time Visual Understanding split (note that video \#332 of the official release cannot be systemically decoded, so its five questions are excluded).
        Its ten task categories are grouped into Perception, Spatial and Event, and Reasoning and Summarization.
        \item OVO-Bench \cite{niu2025ovobench}: 1,468 questions from the Real-Time Visual Perception and Backward Tracing subsets.
        \item Video-MME \cite{fu2024videomme}: 900 videos and 2,700 questions without subtitles, grouped by video length.
        \item EgoSchema \cite{mangalam2023egoschema}: the public 500-question set.
        \item LVBench \cite{wang2024lvbench}: 103 videos and 1,549 questions.
\end{itemize}

\paragraph{Implementation details.}\label{sec:app_general}

We use Qwen3-VL-8B-Instruct \cite{bai2025qwen3vl} as the main model.
All methods share fixed numerical precision and attention implementation (BF16 \cite{kalamkar2019bfloat16} and SDPA attention \cite{paszke2019pytorch,dao2022flashattention}), frame sampling, and prompts.
We protect the first 14 prompt positions and explicitly include them in the KV cache.

StreamingBench, OVO-Bench, Video-MME, EgoSchema, and LVBench share one prompt: the system message ``\texttt{You are a helpful assistant.}'' precedes the video, the user turn is ``\texttt{Question: <question>} / \texttt{Options:} / \texttt{(A) <choice 1>} \dots\ / \texttt{Only give the best option.}'' with one line for each option, and the assistant turn starts with ``\texttt{Best option: (}''.
All methods use greedy decoding with at most 16 new tokens and a repetition penalty 1.1, as done in \cite{keskar2019ctrl}.
All benchmarks use the default Qwen3-VL processor with its built-in resizing and no cropping.
A single-frame chunk is duplicated to fill the temporal patch.

We process videos in chunks of 16 frames.
StreamingBench and OVO-Bench videos are sampled at 1 fps.
On StreamingBench, we use the full original videos without limiting the number of frames and process the chunks up to each question time.
For Video-MME, EgoSchema, and LVBench, we sample at 4 fps if the decoded video duration is shorter than 3 min and at 0.5 fps otherwise.
If this gives more than 768 frames, the rate is lowered to 768 frames over the duration.
On these benchmarks, every question is asked after the last frame without history from other questions, and subtitles and audio are not used.
For the inference time in \cref{fig:time_pareto}, all methods run on a single NVIDIA A100 80GB.

\paragraph{Baselines.}\label{sec:baseline_impl}

We use the official code of each baseline when it is available and slightly modify only what is needed to run all methods on our sampled frames and prompts at each experiment.

\begin{itemize}
    \item HERMES \cite{zhang2026hermes}\footnote{\url{https://github.com/haowei-freesky/HERMES}} scores the cache by the attention from the query vectors of generic guidance prompts, together with recency.
    \item InfiniPot-V \cite{kim2025infinipotv}\footnote{\url{https://github.com/aiha-lab/InfiniPot-V}} selects KVs by the temporal redundancy of their keys and by their value norms.
    When the released code cannot satisfy the exact budget, we truncate the newest frame by value norm so that it holds $n$ KVs.
    \item LiveVLM \cite{ning2026livevlm}\footnote{\url{https://github.com/sjtu-zhao-lab/LiveVLM}} scores the cache by the attention of the latest visual tokens and retains the most recent frames.
    We disable its question-time retrieval of past KVs, which would use KVs stored outside the compressed cache.
    \item StreamMem \cite{yang2025streammem} has no released code, so we implement it from the paper.
    It scores the KVs of each incoming chunk by the attention of a chat-template proxy query.
    \item For CoRDS \cite{mahdizadeh2026cords}\footnote{\url{https://github.com/ailarmhz/CoRDS}}, we use the official code ported to Qwen3-VL with its default hyperparameters and evaluate it on all five benchmarks at the 2K cache budget.
    For CoRDS, we run the selection on the bottom quarter of the layers (layers 0 to 8 of 36) as in the official script, and the other layers use the positions selected at layer 8 so that every layer holds $n$ KVs.
    The 14 system-prompt KVs remain in the cache, and CoRDS selects the other $n-14$ KVs at the token level with a recent window of a quarter of them.
    We reimplement its greedy selection for efficiency and check on sampled steps that it selects KVs identical to those of the official code.
\end{itemize}

\paragraph{Implementation of CASK.}\label{sec:cask_understanding}

The video is encoded chunk by chunk, and the cache is compressed whenever it exceeds the budget.
For CASK, we use at most 2,048 post-RoPE visual queries for each KV head, taken uniformly from the incoming chunk for streaming videos and sampled from all visual tokens observed so far for offline videos.
To include earlier frames without another forward pass, CASK stores the sampled queries in a GPU buffer (151 MB for Qwen3-VL-8B and 58.7 MB for InternVL3-8B).
The evaluation question is appended after compression, and later compression steps exclude question and answer tokens.

For Qwen3-VL-8B, we order the 36 layers by the second eigenvector of the normalized Laplacian of their attention-similarity graph and divide them into four groups of nine.
We fit the groups and the 256-dimensional PCA bases at the first compression step of each video and reuse them as we update the query statistics and costs.
Stochastic greedy selection uses blocks of eight KVs and $\varepsilon=0.01$.
Refinement runs for at most 16 iterations and stops when the proposed relative decrease is at most $10^{-7}$ on all benchmarks and cache budgets.

For InternVL3-8B, we use the settings used in Qwen3-VL-8B with 28 layer groups (one per layer) and blocks of four KVs on all benchmarks and cache budgets.
The number of most recent frames whose KVs are always retained depends on the benchmark, one for Video-MME, two for StreamingBench, and one and two for OVO-Bench at the 1K and 2K cache budgets, respectively, and none for EgoSchema and LVBench, similar to the recent frames that LiveVLM and HERMES also favor.
At the 1K cache budget on OVO-Bench, refinement runs for at most 32 iterations.
For EgoSchema, after each compression, we move the retained KVs to consecutive positions $0,\dots,n-1$ and re-rotate their keys to the new positions.

\paragraph{Additional model backbone.}
We also consider an additional model InternVL3-8B \cite{zhu2025internvl3}, whose language model is Qwen2.5-7B with 28 layers.
Each frame is resized to one $448\times448$ tile and encoded into 256 visual tokens, and the chunks are appended to the cache in order with their positions unchanged, except on EgoSchema.
The benchmarks and decoding pipelines are set as for Qwen3-VL-8B, and we use the 1K and 2K cache budgets.
We use the sampling rule with at most 112 frames per video (seven chunks), so that every position stays within the 32,768 positions supported by its language model.
For streaming videos, we lower the frame rate of each video until the frames up to the last question fit this limit.
The experimental results on InternVL3-8B are reported in \cref{sec:app_second_backbone}.

\subsection{Video generation}\label{sec:gen_metrics}

\paragraph{Benchmarks and evaluation.}

For the experiments in \cref{sec:generation}, we use 70 scenes of DL3DV-10K \cite{ling2023dl3dv} for causal video continuation and 60 scenes for the action-conditioned world model.
For causal video continuation, each generated frame is compared with the real frame from the continuation at the corresponding position using PSNR, SSIM \cite{wang2004ssim}, and LPIPS \cite{zhang2018lpips}, with scores averaged over frames and then over scenes.
We also report the mean of six quality dimensions of VBench \cite{huang2023vbench} (subject and background consistency, temporal flickering, motion smoothness, aesthetic quality, and imaging quality), which needs no real frames.
For the action-conditioned world model, these three metrics compare generated frames that revisit an earlier pose, that is, blocks $b$ and $20-b$ of the 20 generated blocks for $b=1,\dots,9$.

\paragraph{Implementation details.}\label{sec:cask_generation}
For Self Forcing, 69 frames of a DL3DV-10K clip are observed and the next 84 frames are generated at 480$\times$832 pixels and 16 fps, using 70 scenes.
All scenes and methods use the following fixed text prompt, ``A real-world scene filmed by a moving handheld camera.''
The model generates each frame as a VAE latent, which the causal VAE of the model decodes into pixels.
The latents of the observed and generated frames are decoded together, and only the 84 generated frames are evaluated, since decoding the generated latents alone changes the first generated frame.
In CASK, for Self Forcing and Matrix-Game 2.0\footnote{\url{https://github.com/SkyworkAI/Matrix-Game}}, each compression step uses up to 2,048 uniformly spaced visual queries per KV head from the clean forward pass of the newly generated block.
For Self Forcing and Matrix-Game 2.0, CASK uses $G=3$, $r=256$, $k=8$, $\varepsilon=0.01$, $T=16$, and $\tau=10^{-7}$.

\paragraph{Baselines.}
The code base for Self Forcing \cite{huang2025selfforcing} is taken from the authors' repository\footnote{\url{https://github.com/guandeh17/Self-Forcing}}.
\begin{itemize}
    \item Rolling window \cite{huang2025selfforcing} stores the most recent frames.
    \item Sink+window \cite{xiao2023streamingllm}\footnote{\url{https://github.com/mit-han-lab/streaming-llm}} stores the first frames in addition to the most recent frames.
    \item WorldKV \cite{yi2026worldkv}\footnote{\url{https://github.com/cvlab-kaist/WorldKV}} retrieves compressed older blocks, and we adapt its retrieval to our pipeline.
    \item Deep Forcing \cite{yi2025deepforcing} stores sink frames, recent frames, and the KVs that receive high attention from the recent frames.
    \item StableWorld \cite{yang2026stableworld} evicts older frames according to their geometric similarity to the earliest frame.
\end{itemize}

\section{Additional Experiments}\label{sec:app_experiments}

\subsection{Video understanding}\label{sec:sb_per_task}

\paragraph{Overall results (\cref{sec:main_results}).}

In \cref{tab:main_results}, we report the accuracy by task category for StreamingBench and OVO-Bench, by video length for Video-MME, and overall for EgoSchema and LVBench.
CASK achieves the highest accuracy in most settings, and the margin over the strongest baseline is the largest on Video-MME and LVBench.
In backward tracing (BW) of OVO-Bench, CASK achieves the highest accuracy on episodic memory and action sequence identification at the 1K and 2K cache budgets.
The exception is hallucination detection, where every correct answer is ``Unable to answer,'' and CASK (36.56\%) and the full cache (17.20\%) abstain less often than InfiniPot-V (51.08\%) at the 2K cache budget, which supports our hypothesis that a cache storing more distinct objects leads the model to name one of them.
From 1K to 4K, accuracy decreases for each baseline, e.g., from 63.44\% to 24.73\% for LiveVLM.
In \cref{tab:cords}, we further compare CASK with CoRDS, another coverage-based method using value and key distance, and show that CASK is more accurate for every benchmark.

\begin{table}[h!]
\centering
\small
\caption{
\textbf{Video understanding performance comparison.}
Question-answering accuracy (\%, higher is better) for each method and KV cache budget.
Perc.: perception. S\&E: spatial and event understanding. R\&S: reasoning and summarization. RT: real-time. BW: backward tracing.
The best result is in bold and the second best is underlined.
}
\label{tab:main_results}
\setlength{\tabcolsep}{3pt}
\begin{tabular}{cl*{11}{c}}
\toprule
& & \multicolumn{5}{c}{Streaming} & \multicolumn{6}{c}{Offline} \\
\cmidrule(lr){3-7}\cmidrule(l){8-13}
& & \multicolumn{3}{c}{StreamingBench} & \multicolumn{2}{c}{OVO-Bench} & \multicolumn{4}{c}{Video-MME} & \multirow{2}{*}{EgoSchema} & \multirow{2}{*}{LVBench} \\
\cmidrule(lr){3-5}\cmidrule(lr){6-7}\cmidrule(lr){8-11}
Budget & Method & Perc. & S\&E & R\&S & RT & BW & Short & Med. & Long & All & & \\
 \midrule
 & Full cache & 80.77 & 73.45 & 85.17 & 72.50 & 47.90 & 82.00 & 71.11 & 63.33 & 72.15 & 69.60 & 56.23 \\
\midrule
\multirow{5}{*}{1K} & StreamMem \cite{yang2025streammem} & 62.77 & 61.29 & 76.49 & 61.15 & 49.20 & 60.22 & 52.11 & 46.89 & 53.07 & 65.00 & 30.73 \\
 & InfiniPot-V \cite{kim2025infinipotv} & \underline{79.01} & 71.22 & 85.90 & 77.28 & \underline{55.50} & \underline{60.89} & \underline{53.56} & \underline{49.78} & \underline{54.74} & 63.40 & \underline{36.02} \\
 & HERMES \cite{zhang2026hermes} & 75.63 & \underline{71.46} & 84.81 & \underline{78.87} & 50.07 & 50.78 & 47.44 & 47.67 & 48.63 & 62.60 & 32.92 \\
 & LiveVLM \cite{ning2026livevlm} & 74.98 & 67.00 & \underline{86.08} & 78.82 & \textbf{57.92} & 55.33 & 52.11 & 49.67 & 52.37 & \underline{68.20} & 35.38 \\
\oursrow\cellcolor{white} & \textbf{CASK} & \textbf{80.77} & \textbf{77.17} & \textbf{87.70} & \textbf{78.98} & 52.53 & \textbf{67.89} & \textbf{59.78} & \textbf{54.22} & \textbf{60.63} & \textbf{69.20} & \textbf{38.41} \\
\midrule
\multirow{5}{*}{2K} & StreamMem \cite{yang2025streammem} & 66.41 & 66.25 & 80.47 & 64.71 & 49.34 & \underline{66.78} & 55.11 & 48.78 & 56.89 & 65.20 & 32.60 \\
 & InfiniPot-V \cite{kim2025infinipotv} & \underline{80.25} & 75.43 & 87.34 & 78.13 & \textbf{57.06} & 65.44 & \underline{58.78} & 51.67 & \underline{58.63} & 67.60 & \underline{37.70} \\
 & HERMES \cite{zhang2026hermes} & 80.18 & \underline{76.43} & 86.62 & \underline{78.72} & 50.47 & 52.22 & 51.67 & 50.00 & 51.30 & 67.60 & 34.41 \\
 & LiveVLM \cite{ning2026livevlm} & 79.99 & 74.44 & \underline{87.70} & 78.23 & \underline{56.48} & 61.56 & 57.33 & \underline{52.78} & 57.22 & \underline{69.60} & 36.86 \\
\oursrow\cellcolor{white} & \textbf{CASK} & \textbf{81.16} & \textbf{79.16} & \textbf{88.97} & \textbf{79.01} & 54.69 & \textbf{71.44} & \textbf{64.22} & \textbf{56.56} & \textbf{64.07} & \textbf{69.80} & \textbf{41.45} \\
\midrule
\multirow{5}{*}{4K} & StreamMem \cite{yang2025streammem} & 69.53 & 67.49 & 81.56 & 66.97 & 47.45 & \underline{72.11} & 58.00 & 52.22 & 60.78 & 65.20 & 36.60 \\
 & InfiniPot-V \cite{kim2025infinipotv} & 80.90 & 76.67 & 88.43 & 77.63 & \textbf{58.53} & 69.89 & \underline{62.67} & 53.78 & \underline{62.11} & 68.80 & \underline{39.64} \\
 & HERMES \cite{zhang2026hermes} & 81.87 & \underline{77.67} & 87.88 & \textbf{78.90} & 51.14 & 57.00 & 55.22 & 50.78 & 54.33 & \underline{69.80} & 36.02 \\
 & LiveVLM \cite{ning2026livevlm} & \underline{82.13} & 77.42 & \underline{89.33} & 76.79 & 50.74 & 66.89 & 59.56 & \underline{53.89} & 60.11 & \underline{69.80} & 38.15 \\
\oursrow\cellcolor{white} & \textbf{CASK} & \textbf{82.39} & \textbf{78.41} & \textbf{89.51} & \underline{78.49} & \underline{54.06} & \textbf{75.22} & \textbf{66.11} & \textbf{59.00} & \textbf{66.78} & \textbf{70.60} & \textbf{43.45} \\
\bottomrule
\end{tabular}
\end{table}

\begin{table}[h!]
\centering
\small
\caption{
\textbf{Comparison with CoRDS.}
Question-answering accuracy (\%, higher is better) with Qwen3-VL-8B at the 2K cache budget.
}
\label{tab:cords}
\begin{tabular}{l*{11}{c}}
\toprule
& \multicolumn{5}{c}{Streaming} & \multicolumn{6}{c}{Offline} \\
\cmidrule(lr){2-6}\cmidrule(l){7-12}
& \multicolumn{3}{c}{StreamingBench} & \multicolumn{2}{c}{OVO-Bench} & \multicolumn{4}{c}{Video-MME} & \multirow{2}{*}{EgoSchema} & \multirow{2}{*}{LVBench} \\
\cmidrule(lr){2-4}\cmidrule(lr){5-6}\cmidrule(lr){7-10}
Method & Perc. & S\&E & R\&S & RT & BW & Short & Med. & Long & All & & \\
 \midrule
CoRDS \cite{mahdizadeh2026cords} & 77.19 & 69.98 & 86.98 & 76.70 & 51.84 & 67.89 & 59.67 & 51.33 & 59.63 & 66.60 & 37.70 \\
\oursrow \textbf{CASK} & \textbf{81.16} & \textbf{79.16} & \textbf{88.97} & \textbf{79.01} & \textbf{54.69} & \textbf{71.44} & \textbf{64.22} & \textbf{56.56} & \textbf{64.07} & \textbf{69.80} & \textbf{41.45} \\
\bottomrule
\end{tabular}
\end{table}

\paragraph{Detailed results on past events (\cref{sec:main_results}).}\label{sec:app_past_present}
\begin{wraptable}{r}{0.5\linewidth}
\centering
\small
\caption{
\textbf{Questions about earlier and current content.} 
Accuracy (\%) on StreamingBench for the groups at the 1K KV cache budget. Higher is better.
}
\label{tab:app_past_present}
\begin{tabular}{cl*{2}{c}}
\toprule
& & \multicolumn{2}{c}{StreamingBench} \\
\cmidrule(lr){3-4}
Budget & Method & Earlier & Current \\
\midrule
\multirow{5}{*}{1K} & StreamMem \cite{yang2025streammem} & 74.58 & 61.68 \\
 & InfiniPot-V \cite{kim2025infinipotv} & 81.89 & \underline{77.70} \\
 & HERMES \cite{zhang2026hermes} & \underline{82.23} & 74.79 \\
 & LiveVLM \cite{ning2026livevlm} & 81.56 & 73.61 \\
\oursrow\cellcolor{white} & \textbf{CASK} & \textbf{85.88} & \textbf{80.00} \\
\bottomrule
\end{tabular}
\end{wraptable}

Moreover, we divide the questions in StreamingBench into several groups by what they ask, using the benchmark task labels.
The earlier-content group consists of clip summarization, event understanding, and causal reasoning (602 questions).
The current-content group consists of action, attribute, object, spatial, and text-rich understanding and counting (1,785 questions).
The 108 questions on prospective reasoning are in neither group.
In \cref{tab:app_past_present}, we report question-level average of accuracies.
CASK is the most accurate both on questions about earlier content and on questions about current content, so retaining KVs from earlier frames does not come at the cost of the recent content.

\paragraph{Retention of earlier KVs over compression steps (\cref{sec:main_results}).}\label{sec:cache_evolution}
\begin{wrapfigure}{r}{0.35\linewidth}
\centering
\includegraphics[width=\linewidth]{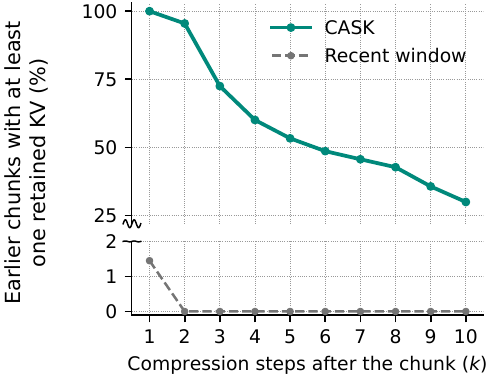}
\caption{
\textbf{Share of earlier chunks that still have a retained KV.}
Share of chunks, over layers, for which at least one KV added in the chunk remains in the cache after $k$ further compression steps, on StreamingBench at the 2K cache budget.
}
\label{fig:cache_age}
\end{wrapfigure}

We measure how long visual KVs remain after compression with CASK and with a cache that stores only the most recent KVs.
We use StreamingBench at the 2K cache budget for this analysis, and CASK uses the same settings used in the experiment for \cref{tab:main_results}.
For each chunk and layer, we check whether at least one KV added in the chunk remains after $k$ further compression steps, and \cref{fig:cache_age} shows the share of chunks for which this holds.
After one further step, 1.4\% of the chunks still have a retained KV with the recent-window cache and none afterwards, whereas with CASK every chunk does, and 95.5\%, 53.3\%, and 30.0\% still do after 2, 5, and 10 steps.
At the last compression step, the oldest KVs that CASK retains come from 30 chunks earlier, out of 33 compression steps (medians over videos), whereas the recent-window cache retains only the current chunk.
CASK retains a KV of an earlier chunk as long as the other selected KVs cannot substitute for it, whereas the recent-window cache evicts KVs by the time of their frames.
CASK also achieves the highest accuracy on earlier content questions, as shown in \cref{tab:app_past_present} at the 1K cache budget.

\paragraph{Results on an additional model (InternVL3-8B).}\label{sec:app_second_backbone}

In \cref{tab:second_backbone}, we report the accuracy with InternVL3-8B at the 1K and 2K cache budgets.
Similarly with the results in Qwen3-VL-8B, CASK achieves the highest accuracy in most settings on both streaming and offline benchmarks.
On Video-MME, CASK achieves 61.00\% and 63.00\% at the 1K and 2K cache budgets, compared with 56.89\% and 59.78\% for the strongest baseline.
On LVBench, CASK achieves 41.06\% and 43.12\%, compared with 37.44\% and 40.15\%.
As similar to Qwen3-VL-8B, CASK at a small cache budget can even be more accurate than the full cache, for example 80.40\% on EgoSchema at the 1K cache budget, compared with 79.00\% for the full cache, and 84.99\% on reasoning and summarization in StreamingBench, compared with 80.65\%.
This is consistent with our hypothesis in \cref{sec:main_results} that removing KVs that other KVs can substitute for also removes distracting near-duplicates.

\begin{table}[h!]
\centering
\small
\caption{
\textbf{Video understanding with an additional model, InternVL3-8B.}
Question-answering accuracy (\%, higher is better) with InternVL3-8B for each method and KV cache budget.
Perc.: perception. S\&E: spatial and event understanding. R\&S: reasoning and summarization. RT: real-time. BW: backward tracing.
The best result is in bold and the second best is underlined.
}
\label{tab:second_backbone}
\setlength{\tabcolsep}{3pt}
\begin{tabular}{cl*{11}{c}}
\toprule
& & \multicolumn{5}{c}{Streaming} & \multicolumn{6}{c}{Offline} \\
\cmidrule(lr){3-7}\cmidrule(l){8-13}
& & \multicolumn{3}{c}{StreamingBench} & \multicolumn{2}{c}{OVO-Bench} & \multicolumn{4}{c}{Video-MME} & \multirow{2}{*}{EgoSchema} & \multirow{2}{*}{LVBench} \\
\cmidrule(lr){3-5}\cmidrule(lr){6-7}\cmidrule(lr){8-11}
Budget & Method & Perc. & S\&E & R\&S & RT & BW & Short & Med. & Long & All & & \\
\midrule
 & Full cache & 69.46 & 72.46 & 80.65 & 66.80 & 45.90 & 75.89 & 64.56 & 55.00 & 65.15 & 79.00 & 45.45 \\
\midrule
\multirow{5}{*}{1K} & StreamMem \cite{yang2025streammem} & 57.76 & 64.02 & 78.48 & 59.40 & 43.81 & \underline{63.89} & 55.33 & 51.44 & \underline{56.89} & 73.60 & 34.99 \\
 & InfiniPot-V \cite{kim2025infinipotv} & 68.03 & \textbf{73.45} & 82.64 & 68.68 & \underline{44.75} & 62.44 & 56.22 & \underline{52.00} & \underline{56.89} & 73.80 & 37.31 \\
 & HERMES \cite{zhang2026hermes} & 68.42 & 72.46 & \underline{83.73} & \textbf{69.96} & 44.04 & 51.78 & 50.11 & 48.22 & 50.04 & 72.40 & 33.70 \\
 & LiveVLM \cite{ning2026livevlm} & \underline{68.55} & 72.46 & 82.64 & \underline{69.71} & 44.62 & 61.33 & \underline{57.56} & 51.67 & 56.85 & \underline{74.60} & \underline{37.44} \\
\oursrow\cellcolor{white} & \textbf{CASK} & \textbf{68.81} & \underline{72.95} & \textbf{84.99} & 69.35 & \textbf{45.90} & \textbf{69.78} & \textbf{60.22} & \textbf{53.00} & \textbf{61.00} & \textbf{80.40} & \textbf{41.06} \\
\midrule
\multirow{5}{*}{2K} & StreamMem \cite{yang2025streammem} & 61.73 & 67.00 & 79.39 & 60.81 & 44.38 & \underline{67.44} & 58.22 & 52.67 & 59.44 & 73.80 & 37.90 \\
 & InfiniPot-V \cite{kim2025infinipotv} & 68.36 & \underline{71.96} & \textbf{83.91} & 69.64 & 44.57 & 64.22 & 57.67 & 51.44 & 57.78 & 75.80 & 38.28 \\
 & HERMES \cite{zhang2026hermes} & \underline{70.44} & 70.72 & \underline{83.54} & \underline{69.85} & \underline{45.90} & 57.56 & 54.78 & 51.44 & 54.59 & 73.00 & 36.93 \\
 & LiveVLM \cite{ning2026livevlm} & 68.81 & 71.71 & 81.74 & 68.31 & 44.85 & 66.22 & \underline{59.67} & \underline{53.44} & \underline{59.78} & \underline{78.40} & \underline{40.15} \\
\oursrow\cellcolor{white} & \textbf{CASK} & \textbf{70.70} & \textbf{72.21} & \underline{83.54} & \textbf{69.96} & \textbf{46.71} & \textbf{72.00} & \textbf{62.22} & \textbf{54.78} & \textbf{63.00} & \textbf{80.20} & \textbf{43.12} \\
\bottomrule
\end{tabular}
\end{table}

\subsection{Video generation}\label{sec:sf_revisit}

\paragraph{Results (\cref{sec:generation}).}

For causal video continuation, we compare generated frames with the corresponding real frames, and for the action-conditioned world model, we compare frames generated at an earlier pose and on returning to it, as described in \cref{sec:gen_metrics}.
As shown in \cref{fig:app_generation}, CASK achieves higher PSNR and SSIM and lower LPIPS than all baselines for causal video continuation at the 18K cache budget.
For causal video continuation at the 18K cache budget, CASK achieves a PSNR of 11.8 and an LPIPS of 0.588, compared with 11.4 and 0.605 for Sink+window.
At the 9K cache budget, its VBench score is 0.829, compared with 0.820 for Sink+window.
For the action-conditioned world model at the 10K cache budget, CASK achieves a PSNR of 11.2 and an SSIM of 0.294, compared with 11.0 for StableWorld and 0.283 for Sink+window.

\begin{figure}[h!]
\centering
\includegraphics[width=0.9\linewidth]{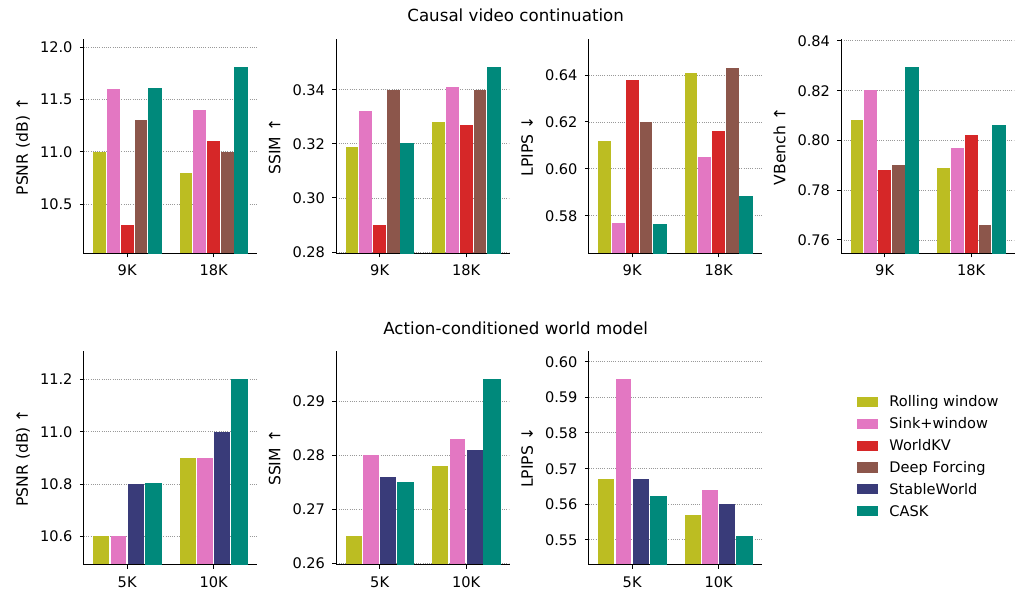}
\caption{
\textbf{Video generation performance.}
Generation quality (PSNR, SSIM, LPIPS, and VBench) for each method and KV cache budget in causal video continuation (top) and the action-conditioned world model (bottom).
Higher PSNR, SSIM, and VBench ($\uparrow$) and lower LPIPS ($\downarrow$) indicate better quality.
WorldKV for the world model is reported in \cref{tab:mg2_trajectory}.
}
\label{fig:app_generation}
\end{figure}

\paragraph{Quality by frame segment and scene type in causal video continuation.}

In \cref{tab:sf_segments}, we report the results of causal video continuation for each segment of generated frames.
CASK uses $q=2{,}048$, $G=3$, $r=256$, $k=8$, $\varepsilon=0.01$, $T=16$, and $\tau=10^{-7}$ at the 18K cache budget.
CASK has the highest PSNR and the lowest LPIPS in every segment.
In \cref{tab:sf_scene_type}, we further report the results for each scene type, and CASK is the best on all three metrics both on scenes where the camera revisits earlier views and on the other scenes.

\begin{table}[h!]
\centering
\small
\caption{
\textbf{Causal video continuation performance by frame segment.}
PSNR, SSIM, and LPIPS of Self Forcing on 70 scenes over generated frames 10 to 28, 29 to 56, and 57 to 84 at the 18K KV cache budget.
Higher PSNR and SSIM ($\uparrow$) and lower LPIPS ($\downarrow$) indicate better quality.
Bold and underline mark the best and second best.
}
\label{tab:sf_segments}
\begin{tabular}{cl*{9}{c}}
\toprule
 & & \multicolumn{3}{c}{PSNR $\uparrow$} & \multicolumn{3}{c}{SSIM $\uparrow$} & \multicolumn{3}{c}{LPIPS $\downarrow$} \\
\cmidrule(lr){3-5}\cmidrule(lr){6-8}\cmidrule(l){9-11}
Budget & Method & 10--28 & 29--56 & 57--84 & 10--28 & 29--56 & 57--84 & 10--28 & 29--56 & 57--84 \\
\midrule
\multirow{5}{*}{18K} & Rolling window \cite{huang2025selfforcing} & 11.68 & 9.94 & 9.44 & 0.340 & 0.306 & 0.305 & 0.565 & 0.701 & 0.726 \\
 & Sink+window \cite{xiao2023streamingllm} & 12.23 & \underline{10.60} & \underline{9.73} & 0.343 & \underline{0.315} & 0.314 & 0.521 & \underline{0.666} & \underline{0.715} \\
 & WorldKV \cite{yi2026worldkv} & \underline{12.49} & 10.21 & 9.46 & \underline{0.352} & 0.304 & 0.290 & \underline{0.518} & 0.677 & 0.721 \\
 & Deep Forcing \cite{yi2025deepforcing} & 11.67 & 10.10 & 9.56 & 0.338 & 0.312 & \textbf{0.321} & 0.573 & 0.713 & 0.739 \\
\oursrow\cellcolor{white} & \textbf{CASK} & \textbf{12.68} & \textbf{11.08} & \textbf{10.16} & \textbf{0.353} & \textbf{0.326} & \underline{0.316} & \textbf{0.501} & \textbf{0.648} & \textbf{0.697} \\
\bottomrule
\end{tabular}
\end{table}

\begin{table}[h!]
\centering
\small
\caption{
\textbf{Causal video continuation performance by scene type.}
PSNR, SSIM, and LPIPS of Self Forcing at the 18K KV cache budget on scenes where the camera revisits earlier views (51 scenes) and on the other scenes (19 scenes).
Higher PSNR and SSIM ($\uparrow$) and lower LPIPS ($\downarrow$) indicate better quality.
Bold and underline mark the best and second best.
}
\label{tab:sf_scene_type}
\begin{tabular}{l*{6}{c}}
\toprule
 & \multicolumn{3}{c}{Revisit (51)} & \multicolumn{3}{c}{Other (19)} \\
\cmidrule(lr){2-4}\cmidrule(l){5-7}
Method & PSNR $\uparrow$ & SSIM $\uparrow$ & LPIPS $\downarrow$ & PSNR $\uparrow$ & SSIM $\uparrow$ & LPIPS $\downarrow$ \\
\midrule
Rolling window \cite{huang2025selfforcing} & 10.68 & 0.322 & 0.641 & 10.97 & 0.346 & 0.640 \\
Sink+window \cite{xiao2023streamingllm} & \underline{11.29} & \underline{0.334} & \underline{0.608} & \underline{11.71} & 0.358 & \underline{0.598} \\
WorldKV \cite{yi2026worldkv} & 10.99 & 0.319 & 0.614 & 11.39 & 0.349 & 0.623 \\
Deep Forcing \cite{yi2025deepforcing} & 10.84 & 0.332 & 0.646 & 11.41 & \underline{0.362} & 0.637 \\
\oursrow\textbf{CASK} & \textbf{11.70} & \textbf{0.338} & \textbf{0.588} & \textbf{12.20} & \textbf{0.373} & \textbf{0.587} \\
\bottomrule
\end{tabular}
\end{table}

\paragraph{Detailed results on the action-conditioned world model.}\label{sec:mg2}

In \cref{tab:mg2_trajectory,tab:mg2_blocks}, we report the revisit consistency and the similarity to the full cache of the action-conditioned world model.
Looking at the revisit performance is to assess whether the cache still holds an earlier scene, since a view generated at a revisit is more likely to be consistent with the first visit when the KVs of that view remain in the cache.
The world model generates each video in 20 blocks of frames, and each action trajectory first moves away from the starting camera pose and then returns along its poses in reverse order, so that block $20-b$ revisits the camera pose of block $b$ for $b=1,\dots,9$.
Following \cref{sec:gen_metrics,sec:generation}, we compare the frames generated at a revisit with those generated at the first visit of the pose, averaged over the nine revisit pairs per trajectory, the three trajectories (A, B, and C) per scene, and 60 scenes.
Trajectory A only rotates the camera in one direction, trajectory B only moves the camera forward, and trajectory C moves the camera forward and then rotates it, and each trajectory then undoes these actions in reverse order to return to its starting pose.
As reported in \cref{tab:mg2_trajectory}, at the 10K cache budget, CASK achieves the highest PSNR and SSIM on frames that revisit earlier camera poses for all three action trajectories.
Its LPIPS is the lowest on trajectories B and C and equals that of the rolling window on trajectory A.
In \cref{tab:mg2_blocks}, we also compare the frames of each generated block with those generated with the full cache, where CASK achieves the lowest LPIPS on average over blocks 10 to 19, in the second half of the trajectory.

\begin{table}[h!]
\centering
\small
\caption{
\textbf{Revisit consistency of the action-conditioned world model by trajectory.}
PSNR, SSIM, and LPIPS between frames generated at a revisited pose with Matrix-Game 2.0 on 60 scenes for each of the three action trajectories (A, B, and C) at the 10K KV cache budget.
Higher PSNR and SSIM ($\uparrow$) and lower LPIPS ($\downarrow$) indicate better consistency.
Bold and underline mark the best and second best.
}
\label{tab:mg2_trajectory}
\begin{tabular}{l*{9}{c}}
\toprule
 & \multicolumn{3}{c}{A} & \multicolumn{3}{c}{B} & \multicolumn{3}{c}{C} \\
\cmidrule(lr){2-4}\cmidrule(lr){5-7}\cmidrule(l){8-10}
Method & PSNR & SSIM & LPIPS & PSNR & SSIM & LPIPS & PSNR & SSIM & LPIPS \\
\midrule
Rolling window \cite{he2025matrixgame2} & \underline{10.72} & 0.273 & \textbf{0.547} & 11.25 & 0.278 & \underline{0.585} & 10.81 & 0.282 & 0.541 \\
Sink+window \cite{xiao2023streamingllm} & 10.69 & \underline{0.280} & 0.565 & 10.93 & 0.275 & 0.594 & \underline{11.07} & \underline{0.293} & \underline{0.534} \\
StableWorld \cite{yang2026stableworld} & 10.71 & 0.279 & 0.557 & \underline{11.32} & \underline{0.279} & 0.587 & 10.96 & 0.287 & 0.537 \\
WorldKV \cite{yi2026worldkv} & 10.65 & 0.272 & \underline{0.551} & 11.15 & 0.275 & 0.587 & 10.92 & 0.284 & 0.536 \\
\oursrow\textbf{CASK} & \textbf{10.96} & \textbf{0.284} & \textbf{0.547} & \textbf{11.50} & \textbf{0.295} & \textbf{0.581} & \textbf{11.27} & \textbf{0.302} & \textbf{0.525} \\
\bottomrule
\end{tabular}
\end{table}

\begin{table}[h!]
\centering
\small
\caption{
\textbf{Similarity of the action-conditioned world model to full cache by block.}
LPIPS between the output of each method and the full-cache output with Matrix-Game 2.0 on 60 scenes at the 10K KV cache budget, at generated blocks 16 and 19 and averaged over blocks 10 to 19.
Lower LPIPS ($\downarrow$) indicates higher similarity.
Bold and underline mark the best and second best.
}
\label{tab:mg2_blocks}
\begin{tabular}{l*{3}{c}}
\toprule
Method & Block 16 & Block 19 & Blocks 10--19 \\
\midrule
Rolling window \cite{he2025matrixgame2} & 0.653 & 0.704 & 0.619 \\
Sink+window \cite{xiao2023streamingllm} & \underline{0.642} & \underline{0.679} & \underline{0.584} \\
StableWorld \cite{yang2026stableworld} & 0.650 & 0.690 & 0.599 \\
WorldKV \cite{yi2026worldkv} & 0.647 & 0.693 & 0.604 \\
\oursrow\textbf{CASK} & \textbf{0.625} & \textbf{0.668} & \textbf{0.578} \\
\bottomrule
\end{tabular}
\end{table}

\subsection{Analysis}\label{sec:app_analysis}

\paragraph{Efficiency comparison: memory and time to first token (TTFT).}

We compare the accuracy of each method with the memory it stores between compression steps and with the time to first token (TTFT) at answer time.
The memory counts the stored KVs with their positions and every buffer a method stores between compression steps, which for CASK are the sampled queries (151 MB) and the PCA bases (9 MB) with Qwen3-VL-8B.
We use Video-MME for this analysis, where the TTFT is the median over five repeats of 18 questions on six videos, all measured on one NVIDIA RTX A6000 GPU, and the accuracy is on the full benchmark.
CASK uses the same settings used in the experiment for \cref{tab:main_results}.
As shown in \cref{fig:state_memory}, CASK achieves higher accuracy than all baselines with less stored memory and at a similar TTFT.
CASK at the 2K cache budget achieves higher accuracy than all baselines at the 4K cache budget (about 600 MB) on Video-MME.

\begin{figure}[h!]
\centering
\includegraphics[width=0.72\linewidth]{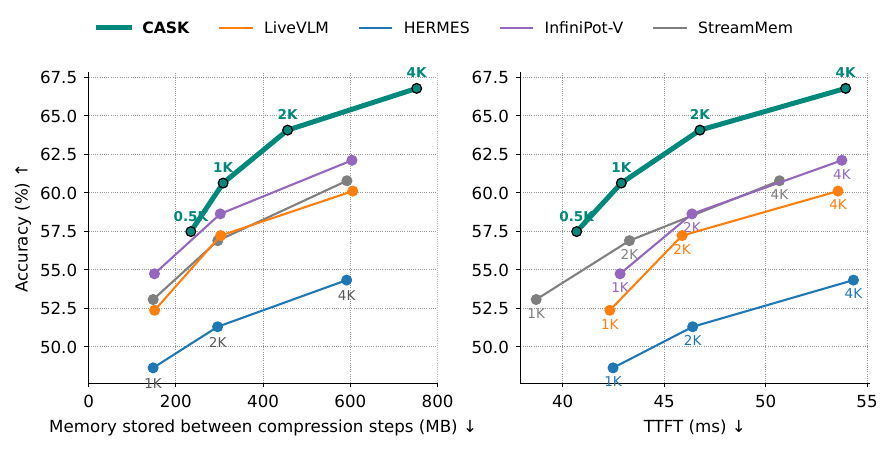}
\caption{
\textbf{Accuracy against stored memory and time to first token (TTFT) on Video-MME.}
Each line connects the cache budgets of one method, and each point is labeled with its budget.
}
\label{fig:state_memory}
\end{figure}

\paragraph{Substitution cost of each method (\cref{sec:analysis}).}

In \cref{fig:app_gen_cost_18k}, we show the substitution cost and the attention output change in causal video continuation at the 18K cache budget.
CASK uses $q=2{,}048$, $G=3$, $r=256$, $k=8$, $\varepsilon=0.01$, $T=16$, and $\tau=10^{-7}$.
Similarly to \cref{fig:gen_cost}, the attention output change of each KV head is $\|\mathbf o_{\mathcal F}-\mathbf o_{\mathcal J}\|_F/\|\mathbf o_{\mathcal F}\|_F$.
Here $\mathbf o_{\mathcal F}$ and $\mathbf o_{\mathcal J}$ are the attention outputs of the 2,048 queries of each denoising pass of the next block computed with all candidates and with the retained KVs, respectively.
The attention output change is averaged over KV heads, layers 0, 6, 12, 18, 24, and 29, denoising passes, and compression steps, and then over scenes.
Both figures use the substitution cost $c$ of \cref{eq:substitution_cost}.
At the 18K cache budget, CASK has the lowest substitution cost, and on average over the compression steps, its attention output change is smaller than that of the rolling window, WorldKV, and Deep Forcing.

\begin{figure}[h!]
\centering
\includegraphics[width=0.5\linewidth]{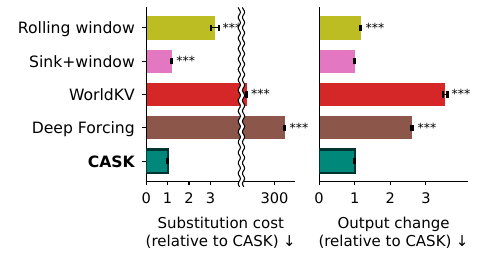}
\caption{
\textbf{Substitution cost and attention output change in causal video continuation.}
Mean and standard error over 70 scenes of the substitution cost and the attention output change of the KVs that each method evicts at the 18K KV cache budget (lower is better).
All values are relative to the CASK mean, which is set to 1.
*** marks $p<0.001$ against CASK (two-sided Wilcoxon signed-rank test over scenes).
}
\label{fig:app_gen_cost_18k}
\end{figure}

\paragraph{Correlation with attention output change (\cref{sec:analysis}).}\label{sec:output_protocol}
We compare the substitution cost $c$, the squared key distance, and the squared value distance as measures of the change in attention output when one KV replaces another.
In each video, we use the compression step right after one chunk arrives.
We use StreamingBench at the 2K cache budget for this analysis.
CASK uses the settings of \cref{tab:main_results}, that is, $q=2{,}048$, $G=4$, $r=256$, $k=8$, $\varepsilon=0.01$, $T=16$, and $\tau=10^{-7}$.
At this step, we take 256 candidate pairs per KV head in the first layer of each of the four layer groups, replace one KV with its substitute, and measure the mean squared change in the attention output on the visual queries used for the cost.

In \cref{fig:cost_vs_change}, we report the Spearman correlation between this change and each measure, computed for each of the 12 videos and each layer group and summarized by the median over videos.
The substitution cost $c$ has medians of 0.55, 0.50, 0.61, and 0.68 in Groups 1 to 4, while the key distance and the value distance have medians between -0.10 and 0.23.
The factorized cost also preserves the order of the exact cost $c$, with a median Spearman correlation of 0.91 (minimum 0.87) over videos and the four layer groups.
The attention output change from one substitution also depends on which visual queries are used.
For one of these videos, we also measure the change under the visual queries of later frames, for all pairs of non-overlapping $3\times3$ blocks of patches in one frame.
Of these pairs, 2.1\% belong to both the 10\% with the smallest change under the visual queries of the compression step and the 10\% with the largest change under the visual queries of a later interval of frames.

\paragraph{Ablation studies (\cref{sec:ablations}).}\label{sec:additional_ablations}

We validate each component of the substitution cost of CASK, $\widetilde c(\mathbf x_i,\mathbf x_j)=w_i(\|\Delta\mathbf v\|^2+4M^2\|\Delta\mathbf k\|_{\mathbf S}^2)$, by changing its components.
CASK uses the same settings used in the experiment for \cref{tab:main_results}.
The cost has three components, the importance $w_i$, the value term $\|\Delta\mathbf v\|^2$, and the key term $\|\Delta\mathbf k\|_{\mathbf S}^2$ weighted by the query statistic $\mathbf S$.
Uniform importance replaces $w_i$ with its average over the candidates of each KV head, attention mass only selects KVs by $w_i$ without the two difference terms, and isotropic query statistic replaces $\mathbf S$ by a multiple of the identity.
For the attention-mass top-$n$ variant, we sum the attention mass of each candidate over the KV heads in each layer group and select the $n-|\mathcal P|$ candidates with the largest sums, together with the protected positions.
In \cref{tab:app_ablation}, we report the accuracy of each variant, and every variant is less accurate than CASK in every reported setting, on Video-MME at the 2K and 4K cache budgets and on StreamingBench at the 2K cache budget.
An observation supporting the motivation of CASK is that, the attention mass $w_{i}$ measures the importance of each KV but not whether a remaining KV can substitute for a removed one, so selecting by it alone can degrade the performance.

\paragraph{Effect of coverage maximization: CASK's KV selection vs. random KV selection.}

At all seven compression steps during generation (after blocks 5 to 11) at the 18K cache budget, we compare the KVs that CASK retains with a random set of as many KVs as CASK retains sampled uniformly from the candidates in five random trials.
CASK uses $q=2{,}048$, $G=3$, $r=256$, $k=8$, $\varepsilon=0.01$, $T=16$, and $\tau=10^{-7}$.
For each step, we compute the attention output change as in \cref{fig:app_gen_cost_18k} on these 70 scenes, where CASK and random selection both choose from the candidate KVs of the videos that CASK generates.
As shown in \cref{tab:gen_same_size}, CASK gives about half the attention output change of random selection on average, with a smaller change in every scene at every step ($p \ll 0.001$ at each step, two-sided Wilcoxon signed-rank test over scenes).

\begin{table}[h!]
    \centering
    \small
    \caption{
    \textbf{Comparison between CASK and random KV selection in terms of the attention output change.}
    Attention output change of the next block (lower is better) at each compression step at the 18K cache budget, averaged over 70 scenes.
    Random selects as many KVs as CASK retains from the candidates of CASK, and the $p$-values are from a two-sided Wilcoxon signed-rank test over scenes.
    Step $t$ is the compression after block $t$.
    }
    \label{tab:gen_same_size}
\begin{tabular}{c|cc|cc}
    \toprule
    Step & CASK & Random & \#Scenes (CASK $<$ Random) & $p$-value \\
    \midrule
    5 & 0.0489 & 0.0926 & 70 (all) & $\ll 0.001$ \\
    6 & 0.0428 & 0.0907 & 70 (all) & $\ll 0.001$ \\
    7 & 0.0438 & 0.0836 & 70 (all) & $\ll 0.001$ \\
    8 & 0.0405 & 0.0802 & 70 (all) & $\ll 0.001$ \\
    9 & 0.0377 & 0.0816 & 70 (all) & $\ll 0.001$ \\
    10 & 0.0358 & 0.0777 & 70 (all) & $\ll 0.001$ \\
    11 & 0.0373 & 0.0792 & 70 (all) & $\ll 0.001$ \\
    \bottomrule
    \end{tabular}
\end{table}

\paragraph{Effect of the selection approximations.}

We compare accuracy and selection time under different settings for layer grouping, the number of KVs added in each round, and the refinement limit.
We use EgoSchema at the 2K cache budget (500 questions) for this analysis and compare CASK with a variant that omits layer grouping and a second variant that also adds one KV at a time with at most 64 refinement iterations.
CASK uses the same settings used in the experiment for \cref{tab:main_results}.
\cref{tab:approx_time} shows the accuracy and the selection time.
The median selection time per video is 1.6 seconds for CASK, 4.6 seconds without layer grouping, and 6.2 seconds for the variant that also adds one KV at a time.
Thus, the approximations in CASK lose only a little accuracy while reducing the selection time by about three to four times.

\begin{table}[h!]
\centering
\small
\caption{
\textbf{Accuracy and selection time of the selection approximations.}
Accuracy is on EgoSchema at the 2K cache budget, and the selection time is the median over its 500 videos on an NVIDIA RTX A6000 GPU.
}
\label{tab:approx_time}
\begin{tabular}{lcc}
\toprule
Method & Accuracy (\%) & Selection time (s) \\
\midrule
\oursrow CASK & 69.80 & 1.6 \\
Omitting layer grouping & 70.20 & 4.6 \\
One KV at a time, no layer grouping & 70.20 & 6.2 \\
\bottomrule
\end{tabular}
\end{table}

\paragraph{Sensitivity to the selection schedule and candidate sampling.}

We consider selection schedule of CASK, which is defined by the number of candidates that it adds at a time and refinement iterations.
We use Video-MME at the 2K cache budget for this analysis.
CASK adds candidates in blocks of eight and allows 16 iterations of refinement, achieving 64.07\%.
The other parameters follow the same settings used in the experiment for \cref{tab:main_results}.
Blocks of 16 with at most four iterations achieve 63.48\%, and blocks of four with at most 32 iterations achieve 63.56\%.
Thus, the performance of CASK is not very sensitive to the selection schedule.

Stochastic greedy selection samples the candidate subsets at random.
We run CASK with three additional random trials with the settings used for \cref{tab:main_results}, changing only the random candidate sampling.
One video did not finish in one run, so we compare the 2,697 questions answered in all three runs and do not count the other three questions as incorrect.
As shown in \cref{tab:hash_seed}, the accuracy ranges from 63.70\% to 63.96\% (mean 63.80\%), and the three runs agree on 2,467 of the 2,697 questions.
This range of 0.26pp is much smaller than the margin of CASK over the best baseline on Video-MME at the 2K cache budget (4.44pp over CoRDS in \cref{tab:cords}).
Hence, we can conclude that CASK is not sensitive to the random candidate sampling.

\begin{table}[h!]
\centering
\small
\caption{
\textbf{Accuracy with different random trials for stochastic greedy selection.}
Accuracy (\%) of CASK on the 2,697 questions in Video-MME answered in all three runs at the 2K KV cache budget.
}
\label{tab:hash_seed}
\begin{tabular}{lcccc}
\toprule
 & Trial 1 & Trial 2 & Trial 3 & Mean \\
\midrule
Accuracy & 63.96 & 63.70 & 63.74 & 63.80 \\
\bottomrule
\end{tabular}
\end{table}

\subsection{Qualitative results}\label{sec:app_qualitative}

\paragraph{Qualitative comparison on causal video continuation.}\label{sec:more_qual_gen}
In \cref{fig:qualitative_more,fig:qualitative_more_b}, we show more example scenes that each method generates in causal video continuation, as in \cref{sec:generation}.
All examples use Self Forcing, with scenes from DL3DV-10K \cite{ling2023dl3dv}.
Rows show the real frames, all four baselines, and CASK.
All examples show frames 1, 17, 51, and 67.

\begin{figure}[h!]
    \centering
    \includegraphics[width=\linewidth]{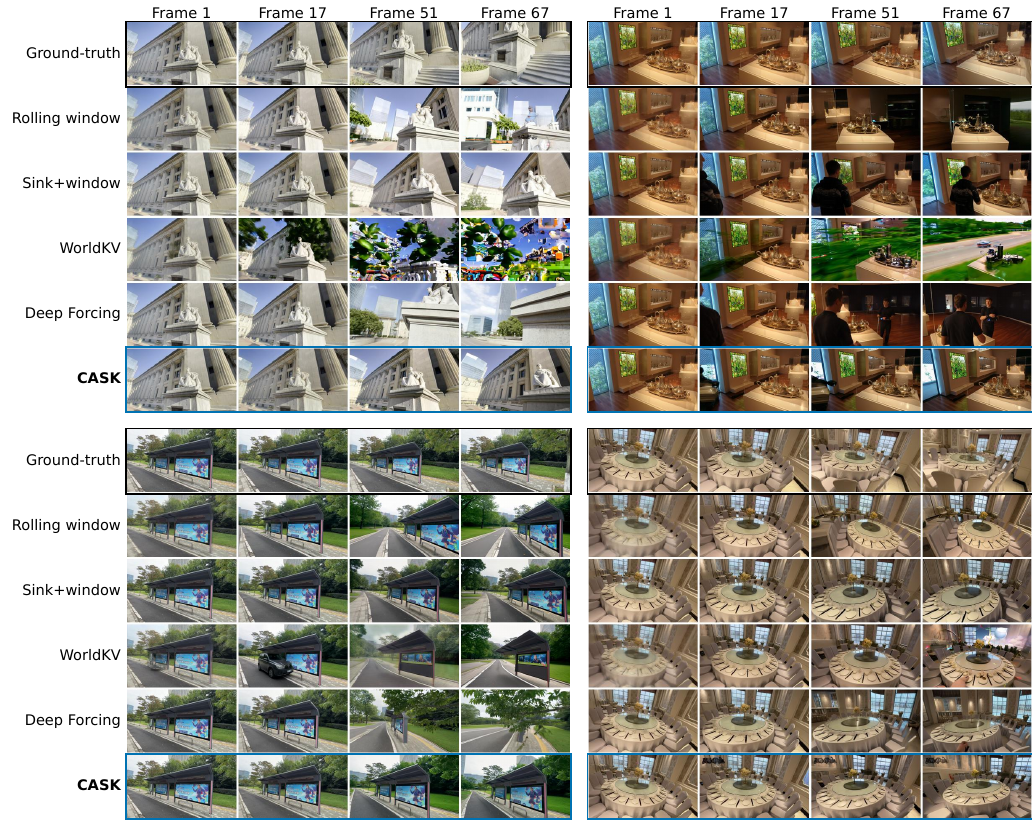}
    \caption{\textbf{Video continuation with Self Forcing (1/2)}. Real frames and generated continuations for four scenes at the 9K KV cache budget.}
    \label{fig:qualitative_more}
\end{figure}
\begin{figure}[h!]
    \centering
    \includegraphics[width=\linewidth]{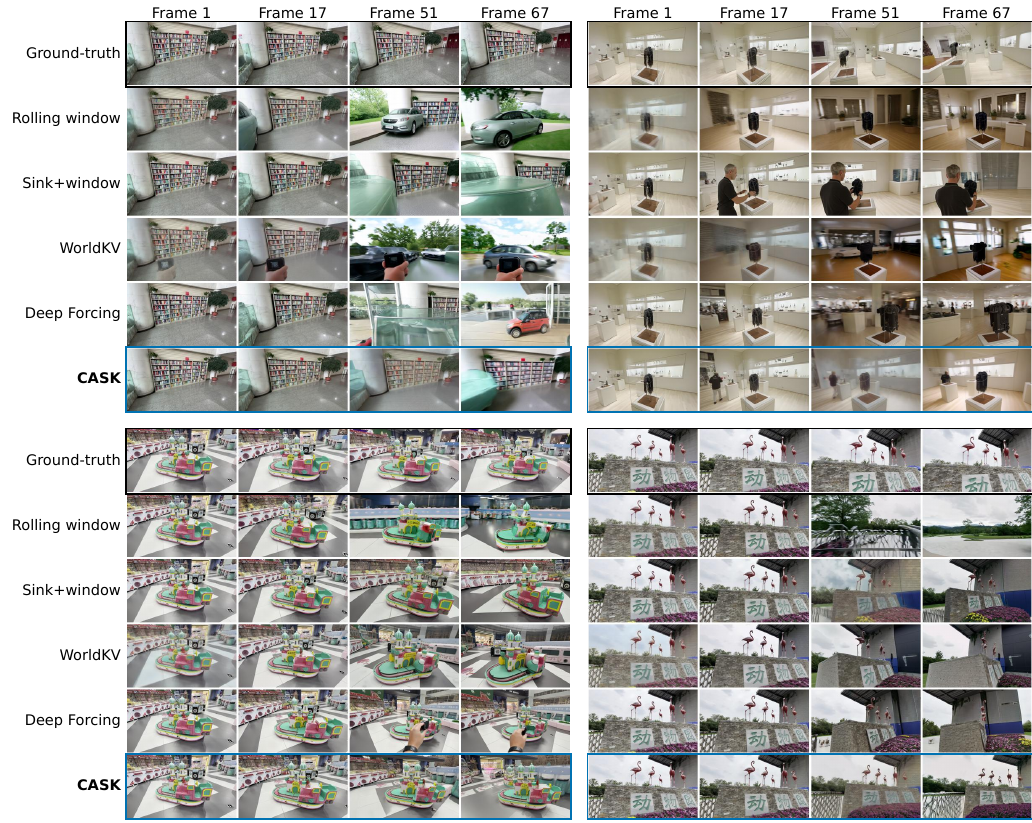}
    \caption{\textbf{Video continuation with Self Forcing (2/2).} Real frames and generated continuations for four scenes at the 18K KV cache budget.
    }
    \label{fig:qualitative_more_b}
\end{figure}

\clearpage
\paragraph{Qualitative comparison on the action-conditioned world model.}

In \cref{fig:mg2_qual_1,fig:mg2_qual_new9}, we show example scenes that each method generates in the action-conditioned world model with Matrix-Game 2.0.
The model generates a scene block by block, with three latent frames per block, and the action trajectory moves the camera back to the poses of blocks 8 and 4 at blocks 12 and 16, respectively, so the frames at blocks 12 and 16 should look like those at blocks 8 and 4.
Rows show the first input frame, all four baselines, and CASK.
All examples use the 10K KV cache budget and show blocks 4, 16, 8, and 12.

\begin{figure}[h!]
    \centering
    \includegraphics[width=\linewidth]{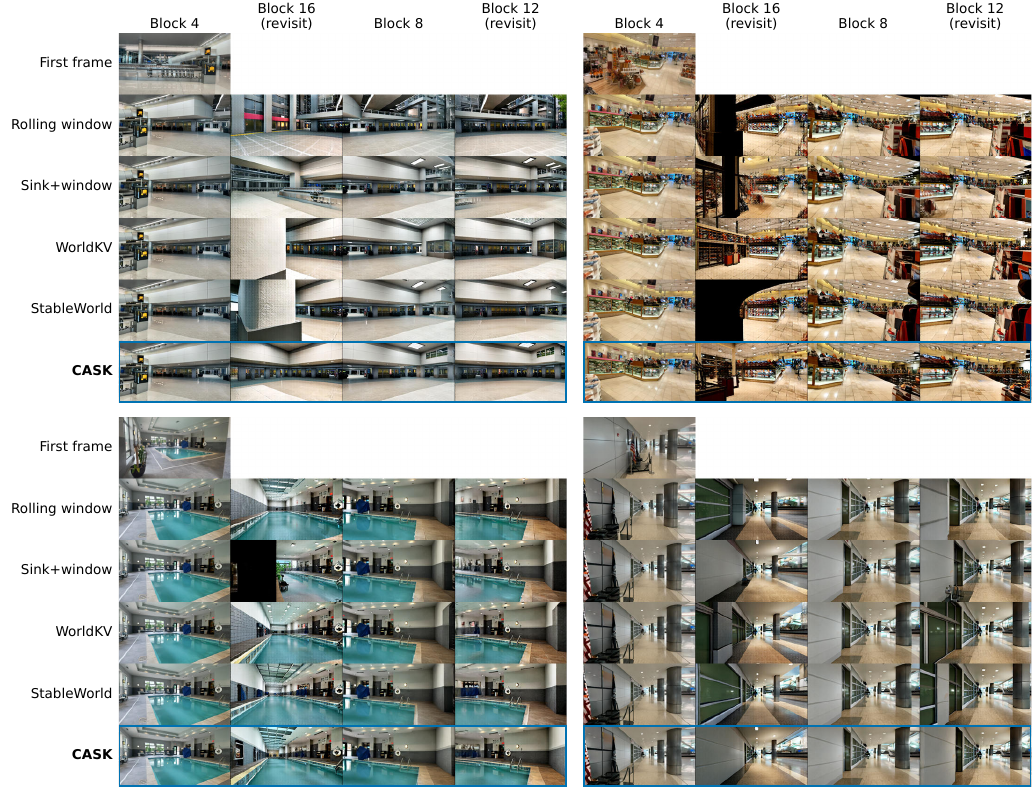}
    \caption{\textbf{Action-conditioned generation with Matrix-Game 2.0 (1/2)}. 
    First input frames and generated blocks for four scenes at the 10K KV cache budget.
    Blocks 16 and 12 revisit the poses of blocks 4 and 8, shown to their left.
    }
    \label{fig:mg2_qual_1}
\end{figure}
\begin{figure}[h!]
    \centering
    \includegraphics[width=\linewidth]{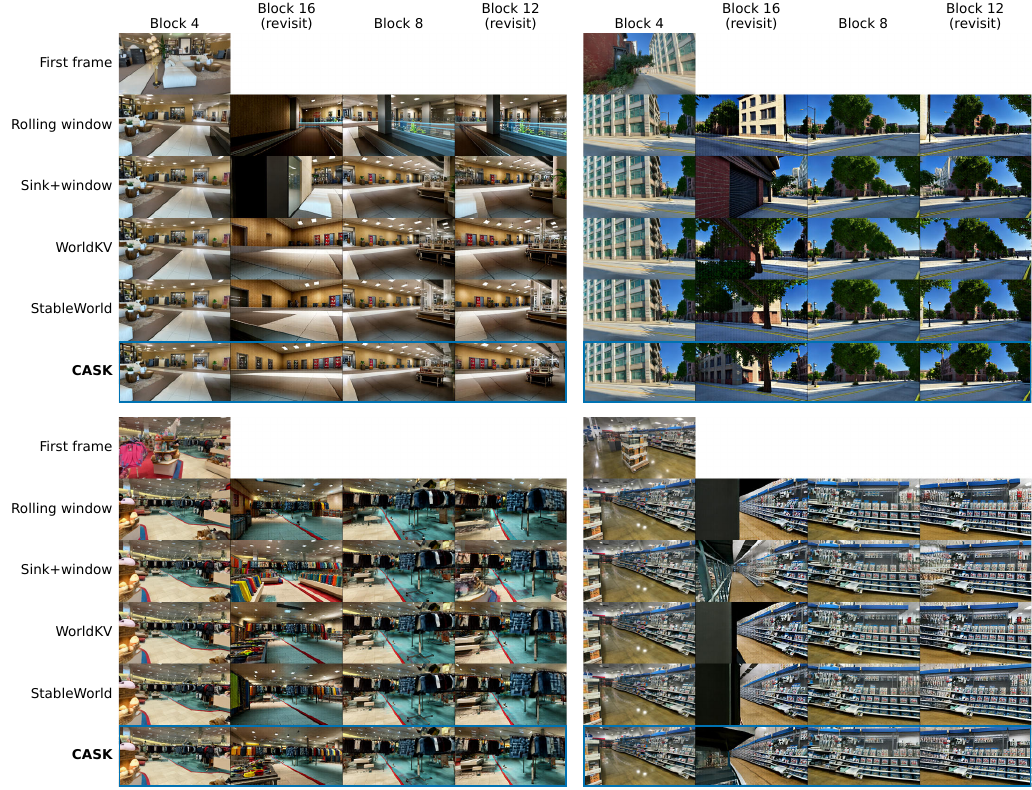}
    \caption{\textbf{Action-conditioned generation with Matrix-Game 2.0 (2/2)}. First input frames and generated blocks for four other scenes at the 10K KV cache budget. Blocks 16 and 12 revisit the poses of blocks 4 and 8, shown to their left.}
    \label{fig:mg2_qual_new9}
\end{figure}

\end{appendix}

\end{document}